\pdfoutput=1
\documentclass[]{gmai}

\usepackage[utf8]{inputenc}
\usepackage{array}
\usepackage{tabularx}
\usepackage{makecell}
\usepackage{longtable}
\usepackage{mdframed}
\usepackage{enumitem}
\setlist[itemize]{itemsep=2pt,topsep=3pt,parsep=0pt}
\setlist[enumerate]{itemsep=2pt,topsep=3pt,parsep=0pt}
\usepackage{float}
\usepackage{xspace}
\usepackage{nicefrac}
\usepackage{xurl}
\usepackage{fontawesome5}
\usepackage{benchmark_table_style}
\usepackage[varqu,varl,scaled=0.95]{zi4}

\graphicspath{{./}{figures/}}
\DeclareMathAlphabet{\mathcal}{OMS}{cmsy}{m}{n}

\newcommand{\SystemNamePlain}{Sage-Med-Harness}
\newcommand{\SystemName}{\SystemNamePlain\xspace}

\newif\iffinalcopy
\finalcopytrue

\NewDocumentCommand{\eqbox}{m}{%
  \tcbox[
    enhanced,
    on line,
    colback=gmaiblue!6,
    colframe=gmaiblue!28,
    boxrule=0.5pt,
    arc=3pt,
    boxsep=0pt,
    left=12pt,
    right=12pt,
    top=5pt,
    bottom=5pt
  ]{\normalfont\fontsize{10.5}{13}\selectfont\strut #1}%
}

\definecolor{gmaiteal}{HTML}{1F7A70}
\definecolor{ApxHead}{HTML}{E9EFF7}     % 表头底色
\definecolor{ApxGroup}{HTML}{F3F6FA}    % 分组 / 汇总行底色
\definecolor{ApxOurs}{HTML}{EDF6F3}     % 本文方法列底色
\definecolor{ApxNotRec}{HTML}{FBE9E7}   % Not recommended
\definecolor{ApxConfirm}{HTML}{FCF4DF}  % Needs confirmation
\newcommand{\apxhead}{\rowcolor{ApxHead}}
\newcommand{\apxgroup}{\rowcolor{ApxGroup}}
\newcommand{\apxmidrule}{\arrayrulecolor{black!35}\midrule\arrayrulecolor{black}}

\newcommand{\promptaccent}{gmaiblue}
\newtcolorbox[auto counter]{promptbox}[2][gmaiblue]{%
  enhanced, breakable,
  colback=#1!2, colframe=#1!45,
  boxrule=0.4pt, leftrule=2pt, arc=1.5pt,
  left=8pt, right=8pt, top=5pt, bottom=5pt,
  colbacktitle=#1!9, coltitle=#1!80!black,
  fonttitle=\sffamily\bfseries\footnotesize,
  toptitle=2pt, bottomtitle=2pt, titlerule=0.4pt,
  title={Prompt~\thetcbcounter\quad\normalfont\sffamily #2},
  fontupper=\footnotesize,
  before upper={\renewcommand{\promptaccent}{#1}\raggedright\setlength{\parskip}{3.5pt}\setlength{\parindent}{0pt}},
  before skip=8pt, after skip=10pt
}
\newtcolorbox{followupbox}[1]{%
  enhanced, breakable,
  colback=black!2, colframe=black!30,
  boxrule=0.4pt, leftrule=2pt, arc=1.5pt,
  left=8pt, right=8pt, top=5pt, bottom=5pt,
  colbacktitle=black!6, coltitle=black!70,
  fonttitle=\sffamily\bfseries\footnotesize,
  toptitle=2pt, bottomtitle=2pt, titlerule=0.4pt,
  title={Added note\quad\normalfont\sffamily #1},
  fontupper=\footnotesize,
  before upper={\raggedright\setlength{\parskip}{3.5pt}\setlength{\parindent}{0pt}},
  before skip=8pt, after skip=10pt
}
\newtcolorbox{promptcodebox}{%
  enhanced, colback=black!4, frame hidden, arc=1pt,
  borderline west={1.2pt}{0pt}{black!30},
  left=6pt, right=6pt, top=3pt, bottom=3pt,
  fontupper=\ttfamily\scriptsize,
  before upper={\raggedright}, before skip=3pt, after skip=4pt
}
\newcommand{\promptcode}[1]{\begin{promptcodebox}#1\end{promptcodebox}}
\newcommand{\promptkey}[1]{{\ttfamily\bfseries\color{\promptaccent!80!black}#1}}

\renewcommand{\paragraph}[1]{\vspace{0.5em}\noindent{\normalsize\bfseries #1}\quad}

\newcommand{\ProjectWebsiteURL}{https://uni-medical.github.io/sage-med-harness-homepage}
\newcommand{\ProjectGithubURL}{https://github.com/uni-medical/Sage-Med-Harness}

\definecolor{halinkcol}{HTML}{1B4F9C}
\newcommand{\halink}[3]{{\hypersetup{hidelinks}\href{#3}{{\color{black!80}#1}\,\textcolor{halinkcol}{#2}}}}
\newcommand{\halinksep}{\hspace{0.9em}\textcolor{black!25}{\rule[-0.15ex]{0.5pt}{1.5ex}}\hspace{0.9em}}
\newcommand{\resourcelinks}{%
  {\small
    \halink{\faGlobe}{Website}{\ProjectWebsiteURL}\halinksep
    \halink{\faGithub}{GitHub}{\ProjectGithubURL}%
  }}

\newif\ifusereportauthor
\usereportauthorfalse

\newcommand{\reportauthorname}{}
\newcommand{\reportauthororg}{}
\newcommand{\reportauthorextra}{}

\newcommand{\reportteamfont}{\fontsize{10.6}{14.2}\selectfont}
\newcommand{\reportorgfont}{\fontsize{10.4}{12.6}\selectfont}
\newcommand{\reportextrafont}{\fontsize{9.4}{11.6}\selectfont}

\newcommand{\reportauthorwithinfo}[3]{%
  \gdef\reportauthorname{#1}%
  \gdef\reportauthororg{#2}%
  \gdef\reportauthorextra{#3}%
  \usereportauthortrue
}

\newcommand{\PaperTitle}{\SystemNamePlain}
\newcommand{\PaperSubtitle}{Scaling Medical Agents with a \\ Co-Evolving Component Ecosystem}
\title{\PaperTitle: \PaperSubtitle}

\hypersetup{
  pdftitle={\PaperTitle: \PaperSubtitle},
  pdfauthor={Jiashi Lin; Jianghan Shen; Chenyu Wang; Jie Huang; Yiling Zhou; Junzhi Ning; Lu Lu; Mouxiao Bian; Yun Zhong; Shaocong Wei; Min Cen; Jiawei Chen; Ye Du; Sida Song; Huihui Xu; Tianbin Li; Diping Song; Jin Ye; Weiqian Zhao; Wei Li; Cheng Tang; Qiujuan Yan; Jinru Ding; Kangkun Mao; Zheng Yuan; Rongzhao Zhang; Fang Yan; Minghui Zhang; Ming Hu; Junjun He; Na Zou; Jie Xu; Yirong Chen; Ziyan Huang}
}

\reportauthorwithinfo{%
  {\normalfont\normalsize\resourcelinks}\\[0.55em]
  Jiashi~Lin\textsuperscript{*},
  Jianghan~Shen\textsuperscript{*},
  Chenyu~Wang,
  Jie~Huang,
  Yiling~Zhou,
  Junzhi~Ning,
  Lu~Lu,
  Mouxiao~Bian,
  Yun~Zhong,
  Shaocong~Wei,
  Min~Cen,
  Jiawei~Chen,
  Ye~Du,
  Sida~Song,
  Huihui~Xu,
  Tianbin~Li,
  Diping~Song,
  Jin~Ye,
  Weiqian~Zhao,
  Wei~Li,
  Cheng~Tang,
  Qiujuan~Yan,
  Jinru~Ding,
  Kangkun~Mao,
  Zheng~Yuan,
  Rongzhao~Zhang,
  Fang~Yan,
  Minghui~Zhang,
  Ming~Hu,
  Junjun~He,
  Na~Zou,
  Jie~Xu,
  Yirong~Chen,
  Ziyan~Huang\textsuperscript{\textdagger}%
}{%
  Shanghai Artificial Intelligence Laboratory%
}{%
  \textsuperscript{*}Equal contribution.\quad
  \textsuperscript{\textdagger}Corresponding author: \href{mailto:huangziyan@pjlab.org.cn}{\texttt{huangziyan@pjlab.org.cn}}.%
}

\abstract{%
Artificial intelligence (AI) co-scientists and co-clinicians are rapidly advancing across biomedical research and clinical care.
However, scaling such agents to diverse medical tasks is hindered by manual harness configuration across domain resources and runtime controls.
Here we introduce \textbf{\SystemNamePlain}, an open framework that builds medical agents on demand by pairing a unified component ecosystem with a co-evolving harness composer.
The ecosystem standardizes over 10,000 medical components, combining open-source domain resources with runtime controls extracted from published studies.
It audits each component for runnability and safety, and links dependencies, compatibility, and alternatives in a relation graph.
For each task, the composer queries this graph to assemble a candidate agent, and an independent evaluator reviews trial runs to guide revisions before verified configurations return to the ecosystem for reuse.
We applied \SystemName in five case studies spanning cancer target prioritization, clinical trial analysis, viral genomics, clinical diagnosis, and digital pathology.
Notably, assembled agents surpassed the per-rank best of 74 nucleotide foundation models across all five viral taxonomic ranks on ViroBench (85.8\% versus 76.0\% Macro-F1), and reproduced AI-based PD-L1 whole-slide scoring with 0.930 intraclass correlation against pathologist scores.
More broadly, \SystemName turns community-wide biomedical advances and verified workflows into an open, continually evolving foundation for generalist medical AI.%
}

\begin{document}
\maketitle

% =============================================================================
% 全文四章结构：
%   1  Introduction
%   2  The \SystemName Framework
%        2.1 System Overview
%        2.2 Unified Medical Component Ecosystem (2.2.1--2.2.3)
%        2.3 Co-Evolving Harness Composer (2.3.1--2.3.3)
%   3  Applications Across Healthcare and Biomedical Research (3.1--3.5)
%   4  Discussion and Conclusion
% =============================================================================

\begin{figure}[H]
  \vspace{-8mm}
  \centering
  \includegraphics[width=0.90\linewidth]{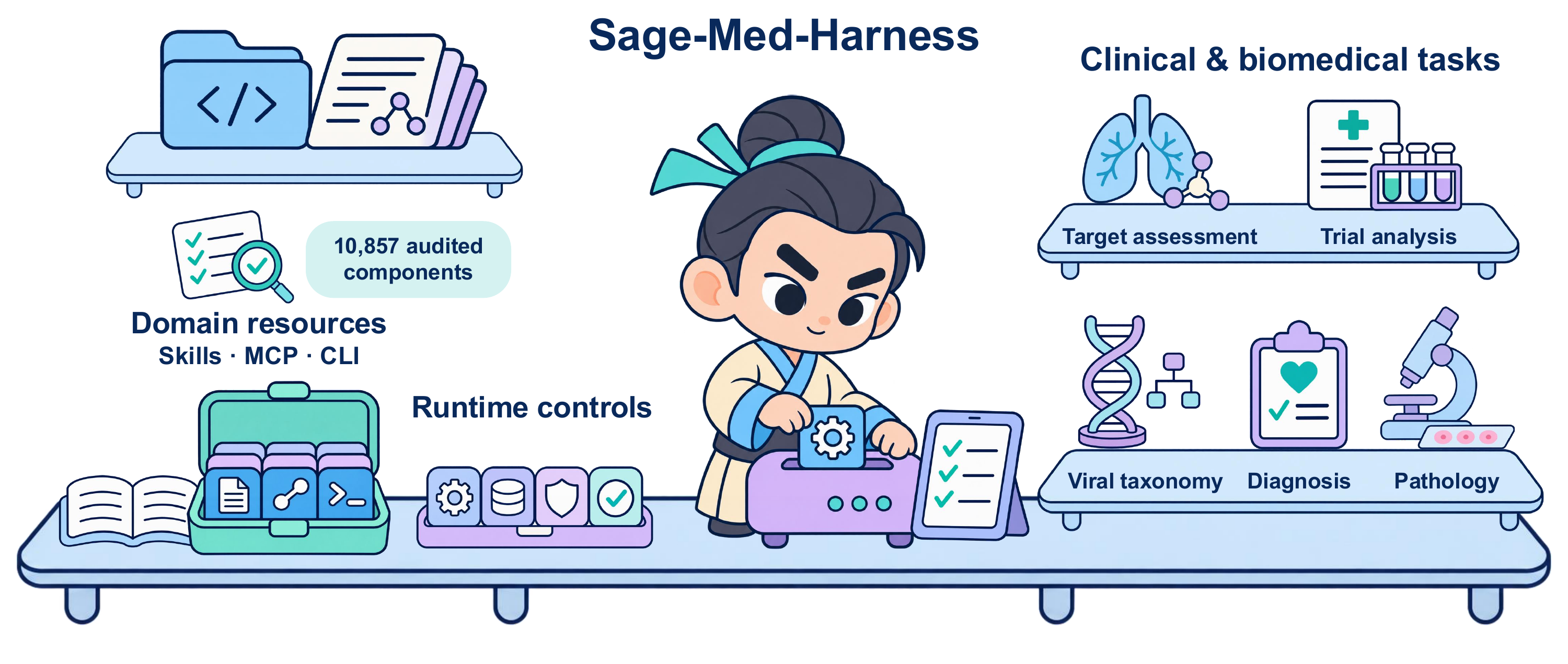}
  % \vspace{-4,,}
\end{figure}

\newpage

% =============================================================================
% 第 1 章：Introduction（负责人：黄子炎｜5 段式精炼正文，不单列重复的贡献列表）
% 写作要点：
%   第 1 段：临床与科研围绕医学证据闭环；底层积木虽可共享，但具体任务在工作流规则、数据权限与验证标准上差异明显，需适配 agent harness（领域资源 + 运行时控制）。
%   第 2 段：三大现状局限：(a) 资源与控制机制分散异构；(b) 缺乏系统化质控；(c) 现有 Agent Harness 僵化或单任务紧耦合难复用。
%   第 3 段：提出 \SystemName（统一质控组件生态 + 协同进化 Harness Composer），按 §2.2 / §2.3 顺序平实展开。
%   第 4 段：生态规模与分布、关系图统计及质控实证结论。
%   第 5 段：五个跨临床与科研端到端工作流验证与总结。
% =============================================================================
\section{Introduction}
\label{sec:introduction}

Across biomedical research and clinical care, artificial intelligence (AI) co-scientists~\cite{boiko2023coscientist,gottweis2026coscientist,ghareeb2026robin,swanson2025virtuallab,huang2026biomni,zhang2026virtualbiotech,roberts2026openscientist,queen2026discoveryagent} and co-clinicians~\cite{tu2025amie,ferber2026mira,nori2026maidxo,zhao2026deeprare,heydari2026pha,zhang2026onpremise} are rapidly advancing as medical agents that review literature, run specialized analyses, and support multi-step decisions~\cite{moor2023gmai}. While these tasks share common databases, guidelines, and analytical tools, they differ widely in how workflows are run, what data can be accessed, and how outputs are verified~\cite{li2026scalingmedicalai}. 
Reliable performance therefore depends not only on the language model, but also on how the surrounding harness configures domain resources and runtime controls for orchestration, context, permissions, and verification~\cite{wang2026medicalharness,guo2026harnesssurvey}.

However, scaling task-specific medical agents remains difficult for three reasons. (a)~\textbf{Fragmented resources and runtime controls.} Efforts such as ToolUniverse~\cite{gao2026tooluniverse} and Paper2Agent~\cite{miao2026paper2agent} help organize and wrap scientific tools. Even so, domain resources remain scattered across formats and registries, while runtime controls stay buried in papers and isolated codebases. (b)~\textbf{Lack of quality and safety auditing.} Third-party components run with the agent's permissions, yet few registries check them before use. Broken installations, malformed definitions, and undisclosed sensitive behaviors therefore create direct operational and privacy risks. (c)~\textbf{Rigid or non-reusable harnesses.} General-purpose biomedical agents~\cite{huang2026biomni,roberts2026openscientist,bu2026biomedagent} apply one fixed harness to every task, whereas specialist medical agents~\cite{ferber2026mira,zhao2026deeprare,gao2025txagent,healthflow2026,chen2026drugharness} tie custom tools and controls to a single application.
% Automated harness search methods~\cite{hu2025adas,lee2026metaharness,lou2026autoharness,qian2026metaskills} optimize prompts or control code over fixed benchmark toolsets, rather than selecting audited medical components or reusing verified configurations across tasks.

Hence, we introduce \textbf{\SystemName} (\Cref{fig:overview}), an open framework that pairs a \textbf{unified medical component ecosystem} with a \textbf{co-evolving harness composer} to build task-specific medical agents on demand. The ecosystem standardizes open-source domain resources alongside runtime controls extracted from published agent studies, audits each component for runnability and safety, and links dependencies, compatibility, and alternatives in a component relation graph. For each task, the composer queries this graph to assemble a candidate agent, and an independent evaluator assesses the assembled agent on trial runs. Guided by this feedback, the composer revises the harness or synthesizes missing components for audit, before verified configurations and newly admitted components return to the ecosystem for reuse.

Our ecosystem includes 10,857 medical components across 14 clinical and biomedical domains: 10,425 open-source resources from 229 repositories and 432 runtime controls from 150 agent papers. These components are linked in a relation graph with 75,182 nodes and 139,016 edges, including 2,811 inter-component relations. Our audit found potential risks in 35.1\% of components (14.2\% not recommended for default use and 20.9\% requiring human confirmation), mainly because sensitive operations such as external service calls, credential use, or code execution were poorly documented.

We applied \SystemName to five end-to-end case studies spanning cancer target prioritization, clinical trial analysis, viral genomics, clinical diagnosis, and digital pathology. In lung cancer target prioritization, an assembled multi-omic agent with provenance and statistical checks linked fibroblast-enriched B7-H3 (\textit{CD276}) upregulation to worse adjusted survival across 477 TCGA patients (overall survival HR~1.62; disease-free survival HR~2.06). In ulcerative colitis, combining trial-registry, pathway, and single-cell tools under memory and provenance controls attributed OSMR$\beta$ trial futility to receptor redundancy across 89,795 stromal cells and showed that a gp130-axis score achieved higher anti-TNF nonresponse AUCs than OSMR alone across all four cohorts (0.834--0.914 vs.~0.651--0.788). In viral genomics, an ecosystem Skill governed by a verification contract reached 85.80\% five-rank mean Macro-F1 on 5,832 holdout genomes, outperforming the per-rank best of 74 nucleotide foundation models (76.03\%) across all five ranks. In clinical diagnosis, coupling a differential-diagnosis Skill with paper-derived orchestration and evidence-grounding controls met every prespecified criterion across a four-round cardiac amyloidosis consultation, suspecting coexisting subtypes before confirmatory pathology was disclosed. In digital pathology, a pathology Skill paired with pretrained models and a verification contract reproduced AI-based PD-L1 scoring of multi-tissue whole-slide images with 0.930 intraclass correlation against pathologist scores ($\mathrm{ICC}(3,k)$; interval MAE~7.59~pp). 
Together, these results show how \SystemName turns community tools, published control designs, and verified workflows into an open, continually evolving foundation for medical agents.

\section{The \SystemName Framework}
\label{sec:framework}
% =============================================================================
% 第 2.1 节：System Overview（负责人：黄子炎）
% 写作说明：
%   1) 全文总览图 Figure 1（\label{fig:overview}，figures/figure1.pdf），图注按 Left / Center / Right 顺次导览；
%      （改图备忘：figure1.pdf 中栏下方右格如由 Component formats 替换为 Quality & safety audit，即与本图注完全对应）
%   2) 第 1 段给出所有医学 Agent 的普适三元分解公式 Eq. (1)，精炼界定 LLM、Base Harness 与两类 Medical Components；
%   3) 第 2 段对比现有固定/硬编码做法，引出 \SystemName 的双层解耦架构（§2.2 生态层 + §2.3 组装层）及原型底座。
% =============================================================================
\subsection{System Overview}
\label{sec:overview}

\begin{figure}[t]
  \centering
  \includegraphics[width=\linewidth]{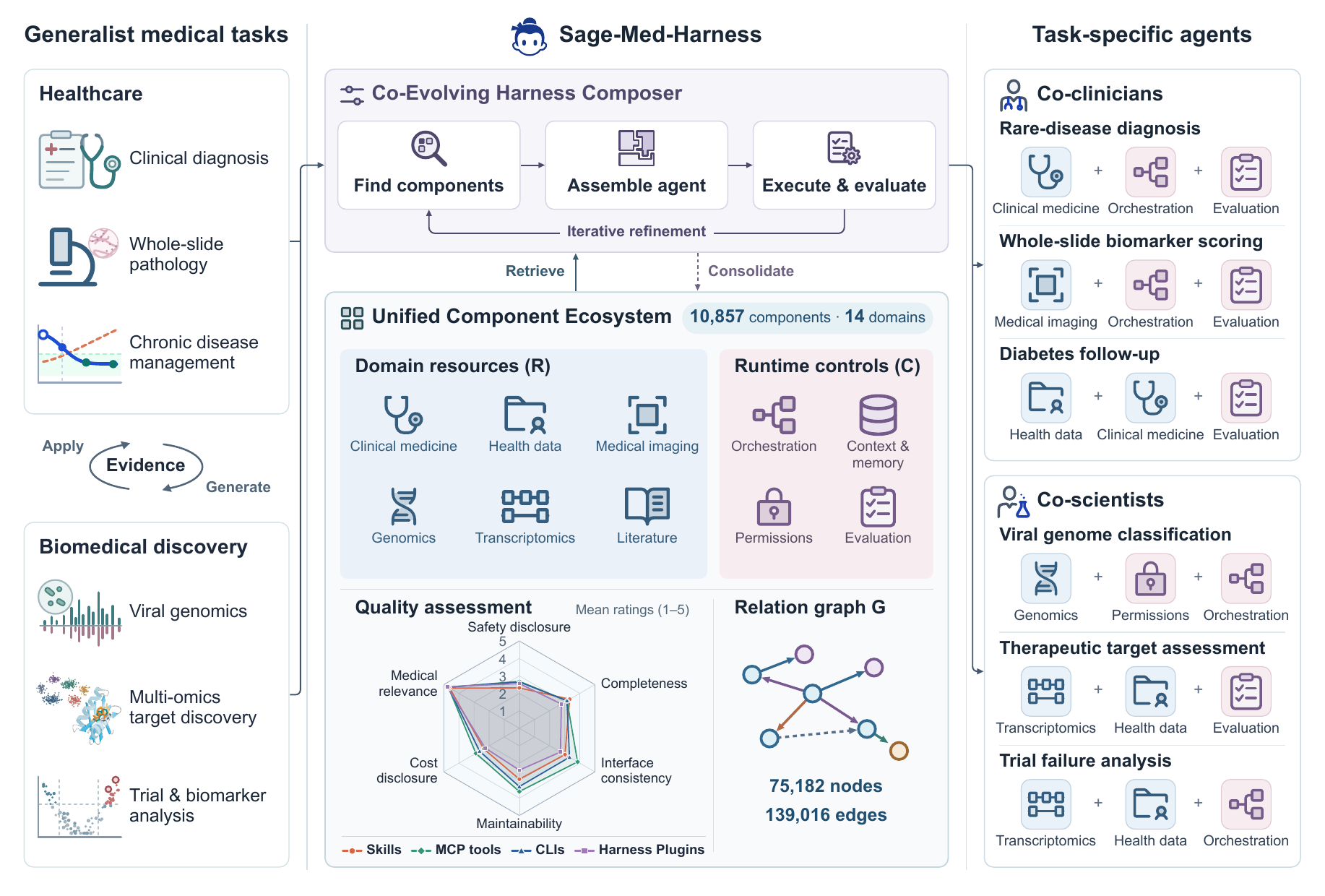}
  \vspace{-6mm}
  \caption{\textbf{Overview of \SystemNamePlain.}
    \textbf{Left},~Generalist medical tasks span healthcare and biomedical discovery through a continuous evidence cycle.
    \textbf{Center},~A unified component ecosystem organizes domain resources ($\mathcal{R}$) and runtime controls ($\mathcal{C}$) with quality assessment and a relation graph ($\mathcal{G}$), while a co-evolving harness composer retrieves components to assemble, evaluate, and refine agents before consolidating verified updates.
    \textbf{Right},~Task-specific $\mathcal{R}$ and $\mathcal{C}$ combinations form specialized co-clinicians and co-scientists.}
  \label{fig:overview}
\end{figure}
\vspace{-2mm}

% Across clinical care and biomedical discovery, we model a \textit{medical agent} as:
% \begin{equation}
%   \eqbox{\textbf{Medical Agent} \;=\; \textbf{LLM} \;+\; \textbf{Base Harness} \;+\; \textbf{Medical Components}}
%   \label{eq:agent-formulation}
% \end{equation}
% The \textbf{LLM} supports language understanding and reasoning, while the \textbf{Base Harness} provides a domain-agnostic runtime with default controls~\cite{yao2023react,wang2025openhands,guo2026harnesssurvey}. \textbf{Medical Components} specialize this baseline at two levels: peripheral \textit{domain resources} ($\mathcal{R}$) supply medical knowledge, data interfaces, and analytical tools within individual steps, whereas core \textit{runtime controls} ($\mathcal{C}$) adapt execution orchestration, context and memory, permission governance, and evaluation and feedback when defaults are insufficient~\cite{wang2026medicalharness}.

Across clinical care and biomedical discovery, we model a \textit{medical agent} as:
\begin{equation}
  \eqbox{\textbf{Medical Agent} \;=\; \textbf{LLM} \;+\; \textbf{Base Harness} \;+\; \textbf{Medical Components}}
  \label{eq:agent-formulation}
\end{equation}
The \textbf{LLM} supports language understanding and reasoning, while the \textbf{Base Harness} provides a domain-agnostic runtime with default controls~\cite{yao2023react,wang2025openhands,guo2026harnesssurvey}. \textbf{Medical Components} specialize this baseline at two levels: peripheral \textit{domain resources} ($\mathcal{R}$) consist of declarative Skills~\cite{agentskillsspec}, structured MCP tools~\cite{mcp2026tools}, and command-line interfaces (CLIs) invoked within individual steps, whereas core \textit{runtime controls} ($\mathcal{C}$) are implemented as Harness Plugins~\cite{deepseek2026harness} that adapt the base runtime across four control types when defaults are insufficient: execution orchestration, context and memory, permission governance, and evaluation and feedback~\cite{wang2026medicalharness}. Throughout this paper, we collectively refer to Skills, MCP tools, CLIs, and Harness Plugins as \textit{components}.

In \SystemName (\Cref{fig:overview}), the \textbf{unified medical component ecosystem} (\Cref{sec:ecosystem}) standardizes, audits, and connects $\mathcal{R}$ and $\mathcal{C}$ components. For each task, the \textbf{co-evolving harness composer} (\Cref{sec:composer}) assembles, evaluates, and refines a medical agent, returning verified updates to the ecosystem.

% =============================================================================
% 第 2.2 节：Unified Medical Component Ecosystem
% 说明：全节合并为单一文件，共用总览图 Figure 2（figure2.pdf），三个子模块职责严格切分：
%         2.2.1 Component Collection and Standardization
%         2.2.2 Safety Auditing and Quality Assessment（数字宏见 sections/qc_numbers.tex）
%         2.2.3 Component Relation Graph
% =============================================================================

% \restoregeometry

\newgeometry{hmargin=2.05cm,top=1.3cm,bottom=1.35cm,footskip=16pt}
\begin{figure}[t!bp]
  \centering
  \includegraphics[width=\linewidth]{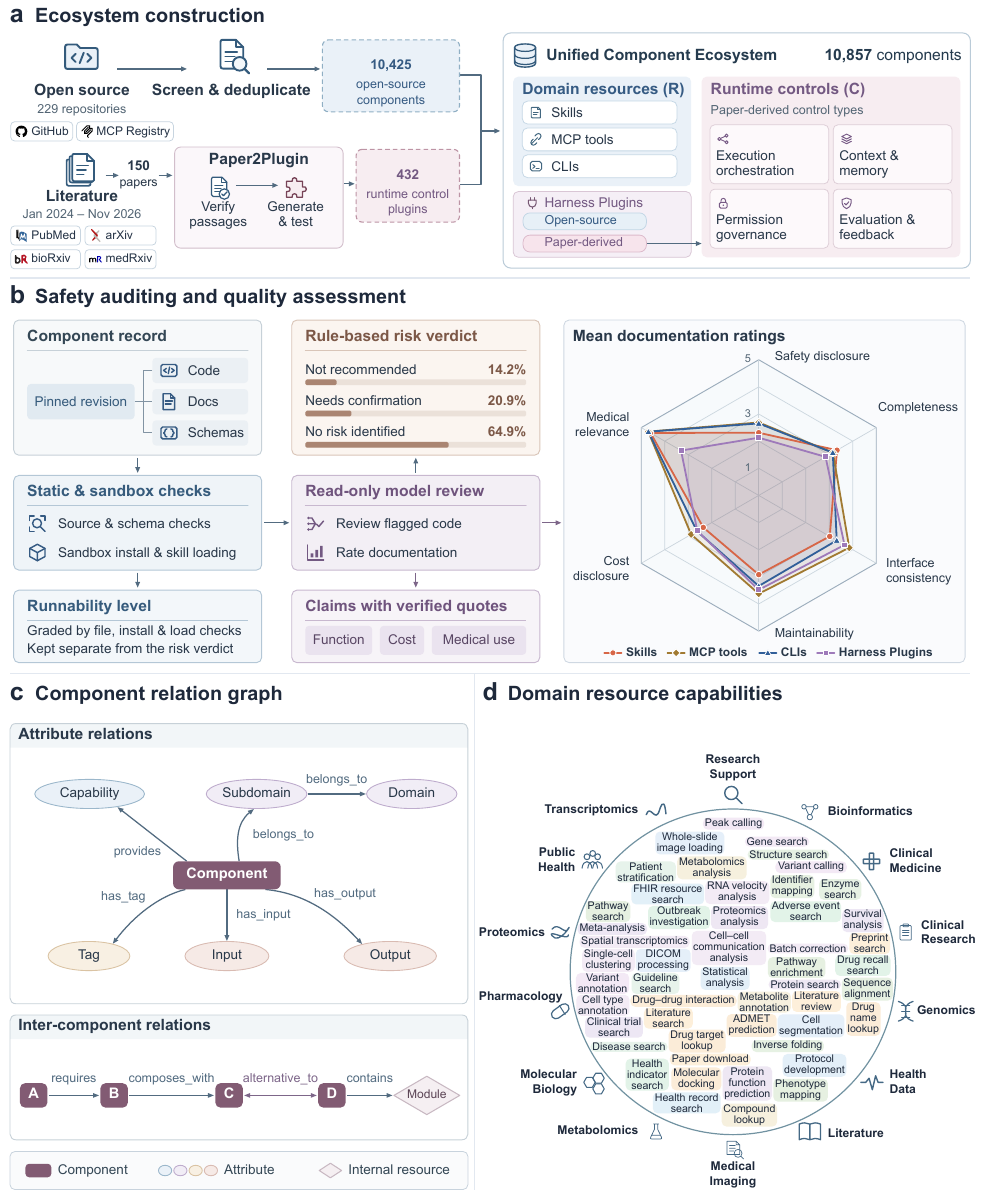}
  \caption{\textbf{Unified medical component ecosystem.}
    \textbf{a},~Collection of open-source components and generation of additional runtime controls from the agent literature using Paper2Plugin.
    \textbf{b},~Risk verdicts combine reviewed code findings with safety-disclosure scores. File, installation, and loading checks determine a separate runnability level. The audit also records claims supported by source quotes. Each radar axis shows the mean 1--5 rating for one documentation dimension within each component format.
    \textbf{c},~The component relation graph ($\mathcal{G}$) links components to shared attributes, other components, and internal resources. The double-headed arrow shows two components that can replace each other under the stated task conditions.
    \textbf{d},~Capabilities covered by domain resources across 14 clinical and biomedical domains.}
  \label{fig:ecosystem}
\end{figure}

\subsection{Unified Medical Component Ecosystem}
\label{sec:ecosystem}

% Generated by drafts/qc-section-20261123/scripts/export_qc_numbers.py.
% Do not edit by hand; rerun the script.
\newcommand{\qcBaselineEntries}{10,425}
\newcommand{\qcBehaviourAll}{3,803}
\newcommand{\qcBehaviourOthers}{427}
\newcommand{\qcBehaviourSafetyHighAll}{113}
\newcommand{\qcBehaviourSafetyHighAllPct}{3.0\%}
\newcommand{\qcBehaviourSafetyHighOthers}{28}
\newcommand{\qcBehaviourSafetyHighTools}{85}
\newcommand{\qcBehaviourSafetyLowOthers}{143}
\newcommand{\qcBehaviourSafetyLowOthersPct}{33.5\%}
\newcommand{\qcBehaviourSafetyLowTools}{1,374}
\newcommand{\qcBehaviourSafetyLowToolsPct}{40.7\%}
\newcommand{\qcBehaviourSafetyMidOthers}{256}
\newcommand{\qcBehaviourSafetyMidTools}{1,917}
\newcommand{\qcBehaviourTools}{3,376}
\newcommand{\qcCapAny}{3,803}
\newcommand{\qcCapAnyCli}{72}
\newcommand{\qcCapAnyMcp}{3,380}
\newcommand{\qcCapAnyMcpPct}{82.0\%}
\newcommand{\qcCapAnyPct}{35.0\%}
\newcommand{\qcCapAnyPlugin}{5}
\newcommand{\qcCapAnySkill}{346}
\newcommand{\qcCapAnySkillPct}{5.7\%}
\newcommand{\qcCapCodeExec}{2,743}
\newcommand{\qcCapCredentials}{3,295}
\newcommand{\qcCapNetwork}{3,137}
\newcommand{\qcCapThirdParty}{21}
\newcommand{\qcCardMedicalRejectedAll}{503}
\newcommand{\qcCardModelFlash}{5,995}
\newcommand{\qcCardModelFlashTool}{4,862}
\newcommand{\qcCardRejectedClaims}{1,333}
\newcommand{\qcCardReviewMissing}{0}
\newcommand{\qcCardValid}{9,524}
\newcommand{\qcCardValidPct}{87.7\%}
\newcommand{\qcCaseDisclosure}{3}
\newcommand{\qcCaseFindings}{2}
\newcommand{\qcCaseMedicalRelevance}{5}
\newcommand{\qcCasePackage}{mcp-epic 0.1.0}
\newcommand{\qcCaseRevision}{5239460}
\newcommand{\qcCaseRunLevel}{3}
\newcommand{\qcCaseRunMax}{5}
\newcommand{\qcCompleteHigh}{2,877}
\newcommand{\qcCompleteLow}{251}
\newcommand{\qcCompleteMid}{7,729}
\newcommand{\qcConfirmedRiskViaPass}{48}
\newcommand{\qcConfirmedRiskViaPrior}{3}
\newcommand{\qcCostHigh}{567}
\newcommand{\qcCostLow}{4,678}
\newcommand{\qcCostMid}{5,612}
\newcommand{\qcDeliveryFailures}{0}
\newcommand{\qcDimAgentBelow}{98}
\newcommand{\qcDimHostBelow}{3,243}
\newcommand{\qcDimMedDataBelow}{37}
\newcommand{\qcDimSupplyBelow}{792}
\newcommand{\qcDisclosureGap}{2,683}
\newcommand{\qcEntries}{10,857}
\newcommand{\qcEntriesConfirmedHit}{51}
\newcommand{\qcEntriesFpRemoved}{106}
\newcommand{\qcExecHigh}{4,690}
\newcommand{\qcExecLow}{1,193}
\newcommand{\qcExecMid}{4,974}
\newcommand{\qcFlagged}{3,811}
\newcommand{\qcFlaggedByDisclosure}{3,690}
\newcommand{\qcFlaggedByDisclosurePct}{96.8\%}
\newcommand{\qcHandlesMedicalData}{4,627}
\newcommand{\qcHitAttention}{257}
\newcommand{\qcHitAttentionPct}{76.5\%}
\newcommand{\qcHitConfirmed}{38}
\newcommand{\qcHitConfirmedPct}{11.3\%}
\newcommand{\qcHitFalsePositive}{41}
\newcommand{\qcHitFalsePositivePct}{12.2\%}
\newcommand{\qcHitMajority}{68}
\newcommand{\qcHitModel}{deepseek-v4-flash}
\newcommand{\qcHitModelBase}{deepseek-v4-flash}
\newcommand{\qcHitModelPaper}{deepseek-v4-flash}
\newcommand{\qcHitOpenSplit}{68}
\newcommand{\qcHitOpenUnanimous}{189}
\newcommand{\qcHitRequests}{1,008}
\newcommand{\qcHitSites}{341}
\newcommand{\qcHitSitesReviewed}{336}
\newcommand{\qcHitSitesReviewedBase}{328}
\newcommand{\qcHitSitesReviewedPaper}{8}
\newcommand{\qcHitUnanimous}{268}
\newcommand{\qcJudgeFlash}{18}
\newcommand{\qcJudgeFlashLatest}{4,547}
\newcommand{\qcJudgeFlashPlugin}{432}
\newcommand{\qcJudgeFlashTool}{4,115}
\newcommand{\qcJudgeLuna}{6,292}
\newcommand{\qcLoadHtmlComment}{633}
\newcommand{\qcLoadInvalidName}{216}
\newcommand{\qcLoadInvalidYaml}{377}
\newcommand{\qcLoadMissingFrontmatter}{89}
\newcommand{\qcLoadMissingNameDesc}{92}
\newcommand{\qcLoadNoSkillMd}{5}
\newcommand{\qcMaintainHigh}{3,062}
\newcommand{\qcMaintainLow}{704}
\newcommand{\qcMaintainMid}{7,091}
\newcommand{\qcManifestBaseline}{10,857}
\newcommand{\qcMedicalHigh}{9,369}
\newcommand{\qcMedicalLow}{504}
\newcommand{\qcMedicalMid}{984}
\newcommand{\qcNotRecWithoutConfirmed}{1,488}
\newcommand{\qcPaperPluginEntries}{432}
\newcommand{\qcPkgInstallFailed}{39}
\newcommand{\qcPkgInstallUnfinished}{17}
\newcommand{\qcPkgInstalled}{4,067}
\newcommand{\qcPkgInstalledPct}{85.7\%}
\newcommand{\qcPkgTotal}{4,748}
\newcommand{\qcPkgUntested}{625}
\newcommand{\qcPriorConfirmed}{7}
\newcommand{\qcPriorDismissed}{25}
\newcommand{\qcPriorOpen}{218}
\newcommand{\qcPriorReviewSites}{250}
\newcommand{\qcProfileChecks}{10}
\newcommand{\qcRuleConfirmedRisk}{51}
\newcommand{\qcRuleMissingCheck}{0}
\newcommand{\qcRuleNewCapability}{0}
\newcommand{\qcRuleOpenHit}{3,285}
\newcommand{\qcRuleOpenHitTools}{3,187}
\newcommand{\qcRuleOpenHitToolsPct}{97.0\%}
\newcommand{\qcRulePartialDisclosure}{2,173}
\newcommand{\qcRuleThirdParty}{21}
\newcommand{\qcRuleUndisclosedBehavior}{1,517}
\newcommand{\qcRunLevelFour}{4,503}
\newcommand{\qcRunLevelOne}{376}
\newcommand{\qcRunLevelThree}{5,289}
\newcommand{\qcRunLevelTwo}{681}
\newcommand{\qcRunLevelZero}{8}
\newcommand{\qcSafetyHigh}{519}
\newcommand{\qcSafetyLow}{6,065}
\newcommand{\qcSafetyLowOthers}{4,579}
\newcommand{\qcSafetyLowOthersPct}{67.9\%}
\newcommand{\qcSafetyLowPct}{55.9\%}
\newcommand{\qcSafetyLowTools}{1,486}
\newcommand{\qcSafetyLowToolsPct}{36.1\%}
\newcommand{\qcSafetyMid}{4,273}
\newcommand{\qcScannedEntries}{10,864}
\newcommand{\qcScopeDirect}{9,369}
\newcommand{\qcScopeDirectPct}{86.3\%}
\newcommand{\qcScopeNone}{504}
\newcommand{\qcScopePartial}{984}
\newcommand{\qcScoredOthers}{6,742}
\newcommand{\qcScoredSplitTools}{4,115}
\newcommand{\qcSkillLoadable}{4,697}
\newcommand{\qcSkillLoadablePct}{76.9\%}
\newcommand{\qcSkillNotLoadable}{1,412}
\newcommand{\qcSkillNotLoadablePct}{23.1\%}
\newcommand{\qcSkillSandboxChecked}{6,109}
\newcommand{\qcSplitProviders}{113}
\newcommand{\qcSplitTools}{4,122}
\newcommand{\qcStabBandComplete}{79.8\%}
\newcommand{\qcStabBandCost}{78.5\%}
\newcommand{\qcStabBandExec}{74.2\%}
\newcommand{\qcStabBandMaintain}{89.3\%}
\newcommand{\qcStabBandMax}{90.0\%}
\newcommand{\qcStabBandMedical}{92.7\%}
\newcommand{\qcStabBandMin}{74.2\%}
\newcommand{\qcStabBandSafety}{90.0\%}
\newcommand{\qcStabDiffPairs}{683}
\newcommand{\qcStabDiffShare}{19.0\%}
\newcommand{\qcStabOnePointShare}{95.3\%}
\newcommand{\qcStabPairs}{600}
\newcommand{\qcStabRatingPairs}{3,600}
\newcommand{\qcStabRiskAgreement}{100.0\%}
\newcommand{\qcStabRiskUnitsChanged}{0}
\newcommand{\qcStabRuns}{6}
\newcommand{\qcStabUnits}{40}
\newcommand{\qcStaticCatAttention}{3,739}
\newcommand{\qcStaticCatConfirmed}{69}
\newcommand{\qcStaticCatNone}{7,049}
\newcommand{\qcStaticFull}{7,070}
\newcommand{\qcStaticFullPct}{65.1\%}
\newcommand{\qcStaticHigh}{3,598}
\newcommand{\qcStaticLow}{189}
\newcommand{\qcToolNotRecRtwo}{1,377}
\newcommand{\qcToolNotRecRtwoAtwo}{1,357}
\newcommand{\qcToolNotRecShare}{90.1\%}
\newcommand{\qcToolUniverseConfirm}{1,448}
\newcommand{\qcToolUniverseNoRisk}{0}
\newcommand{\qcToolUniverseNotRec}{1,205}
\newcommand{\qcToolUniverseShare}{64.3\%}
\newcommand{\qcToolUniverseTools}{2,653}
\newcommand{\qcTypeCli}{185}
\newcommand{\qcTypeMcp}{4,123}
\newcommand{\qcTypePlugin}{440}
\newcommand{\qcTypePluginBaseline}{8}
\newcommand{\qcTypePluginPaper}{432}
\newcommand{\qcTypeSkill}{6,109}
\newcommand{\qcUnscoredEntries}{7}
\newcommand{\qcUnscoredRepos}{2}
\newcommand{\qcVerdictConfirm}{2,272}
\newcommand{\qcVerdictConfirmCli}{47}
\newcommand{\qcVerdictConfirmMcp}{1,990}
\newcommand{\qcVerdictConfirmPct}{20.9\%}
\newcommand{\qcVerdictConfirmPlugin}{3}
\newcommand{\qcVerdictConfirmSkill}{232}
\newcommand{\qcVerdictNoRisk}{7,046}
\newcommand{\qcVerdictNoRiskCli}{104}
\newcommand{\qcVerdictNoRiskMcp}{746}
\newcommand{\qcVerdictNoRiskPct}{64.9\%}
\newcommand{\qcVerdictNoRiskPlugin}{436}
\newcommand{\qcVerdictNoRiskSkill}{5,760}
\newcommand{\qcVerdictNotRec}{1,539}
\newcommand{\qcVerdictNotRecCli}{34}
\newcommand{\qcVerdictNotRecMcp}{1,387}
\newcommand{\qcVerdictNotRecMcpPct}{33.6\%}
\newcommand{\qcVerdictNotRecPct}{14.2\%}
\newcommand{\qcVerdictNotRecPlugin}{1}
\newcommand{\qcVerdictNotRecSkill}{117}
\newcommand{\qcVerdictNotRecSkillPct}{1.9\%}

\subsubsection{Component Collection}
\label{sec:eco-collection}

% To organize heterogeneous biomedical tools and control logic in a common catalog, we define each \textit{component} as the smallest unit of retrieval, auditing, and selection. A multi-tool MCP server or biomedical software suite~\cite{gao2026tooluniverse}, for example, shares a single version-pinned package while exposing each query or analytical function as an independent entry. Agents can therefore mount individual functions without loading hundreds of unrelated tools into context, and every entry remains traceable to specific source files and line numbers. Each record stores its identifier, role, format, pinned package reference, source code, interface schema, and documentation. Peripheral domain resources ($\mathcal{R}$) are invoked within individual steps through declarative Skills~\cite{agentskillsspec}, structured MCP tools~\cite{mcp2026tools}, or command-line interfaces (CLIs), whereas core runtime controls ($\mathcal{C}$) are implemented as Harness Plugins~\cite{deepseek2026harness} whose runtime hooks govern session state, tool routing, permission checks, and output verification.

We collect open-source components from GitHub and 19 public directories and registries (\Cref{sec:appendix-ecosystem}). Starting from 6,592 candidate repositories, we screen for supported formats and documented clinical or biomedical use, then extract and deduplicate components at pinned source commits. A single repository can yield multiple independent components, such as individual Skills in a collection, distinct tools from an MCP server, or separate command-line utilities,  each screened individually for biomedical relevance.
Because runtime controls rarely appear as standalone packages and instead remain embedded in published agent workflows, we also search PubMed, arXiv, bioRxiv, medRxiv, and curated survey bibliographies~\cite{xu2026healthcareagents} from January 2024 to November 2026. 
Screening 3,174 candidate medical agent studies yields 150 full-text papers that describe concrete control designs. 
For each paper, our automated extraction pipeline, Paper2Plugin, identifies supported control categories, checks cited passages against the full text, and generates one Harness Plugin with behavioral tests per category. 
Only plugins that pass clean installation and loading, paper-grounded behavioral testing, and end-to-end execution in an isolated agent loop are admitted.

The resulting ecosystem contains \qcEntries{} components (\Cref{fig:ecosystem}a): \qcBaselineEntries{} extracted from 229 open-source repositories and \qcPaperPluginEntries{} generated by Paper2Plugin, spanning \qcTypeSkill{} Skills, \qcTypeMcp{} MCP tools, \qcTypeCli{} CLIs, and \qcTypePlugin{} Harness Plugins. Among the paper-derived runtime controls, 145 govern execution orchestration (e.g.,~\cite{nori2026maidxo,ghareeb2026robin}), 130 context and memory (e.g.,~\cite{alber2026cellvoyager,wang2026deepevidence}), 29 permission governance (e.g.,~\cite{roberts2026openscientist,goldblum2026epilepsy}), and 128 evaluation and feedback (e.g.,~\cite{zhang2026onpremise,gallifant2026aegis,ifargan2025datatopaper}).

\subsubsection{Safety Auditing and Quality Assessment}
\label{sec:eco-qc}

Components collected from open-source repositories run with the agent's permissions, yet most have never undergone systematic quality control, so using them directly compromises both runnability and safety.
For example, some fail to install or load, while others call external services, read credentials, or handle patient data but do not disclose these behaviors in their documentation. 
These risks to clinical workflows and patient privacy must be identified before an agent is assembled, so we audit every component in the ecosystem.

The audit combines static and sandbox checks, a read-only model review, and fixed rules (\Cref{sec:appendix-qc}). Static checks record what a component's code can do, scanning its pinned source across 12 security domains for operations such as external calls, credential use, or code execution. Sandbox checks then test whether it runs by installing each package and loading each Skill without running its code. The model review handles what these checks cannot settle. It examines each flagged line in its code context and confirms or dismisses a finding only when three runs of the main review pass agree. It also rates each component's documentation from 1 to 5 on six dimensions: safety disclosure, completeness, interface consistency, maintainability, cost disclosure, and medical relevance. Seven fixed rules (\Cref{tab:qc-rules}), not the model review, then set the verdict from the reviewed findings and the safety-disclosure rating. Each component's \textit{audit card} reports this verdict, its runnability level, and its ratings, together with the functional, cost, and medical claims extracted from its documentation (\Cref{fig:ecosystem}b).

Across all \qcEntries{} components, \qcVerdictNotRecPct{} receive \textit{Not recommended}, \qcVerdictConfirmPct{} \textit{Needs confirmation}, and \qcVerdictNoRiskPct{} \textit{No risk identified} (\Cref{fig:ecosystem}b). These components are labeled rather than removed, so the composer can exclude those not recommended by default and send those needing confirmation to human review. Together with the six ratings, which can help rank components with similar functions, the audit makes the risks and quality of each component visible before an agent is assembled.

% \begin{figure}[!thb]
%   \centering
%   \includegraphics[width=\linewidth]{figure3.pdf}
%   \caption{\textbf{Co-evolving harness composer.}
%     \textbf{a},~Just-in-time harness assembly reuses or adapts a matched specification from the agent library, or traverses the component relation graph ($\mathcal{G}$) with schema and audit-card filtering to select minimal domain resources ($\mathcal{R}$) while configuring task-specific runtime controls ($\mathcal{C}$) into an initial agent.
%     \textbf{b},~Iterative harness evolution executes the candidate agent in an isolated sandbox, assesses traces and outputs with a frozen independent evaluator ($\Phi$), applies targeted revisions to bottleneck layers, and accepts candidates under gated criteria within resource limits.
%     \textbf{c},~When revision exposes a missing capability, the composer generates a runtime control or builds a domain resource. Only components admitted by the ecosystem audit (\Cref{fig:ecosystem}b) can be used in the next iteration.
%     \textbf{d},~Ecosystem consolidation archives version-pinned, model-agnostic specifications in the agent library for direct reuse or warm-start adaptation, and updates $\mathcal{G}$ with admitted components, validated pairings under observed use conditions, and quarantined defective revisions.}
%   \label{fig:metaharness}
% \end{figure}

\subsubsection{Component Relation Graph Construction}
\label{sec:eco-relations}

Representing components as isolated entries obscures their functional relationships and dependencies. We therefore unify the schema across all \qcEntries{} components and construct a relation graph, $\mathcal{G}$ (\Cref{fig:ecosystem}c). At the attribute level, $\mathcal{G}$ links each component to four shared node types: standardized task capabilities, descriptive tags, input/output data formats, and a 14-domain clinical and biomedical taxonomy (\Cref{fig:ecosystem}d).

At the component level, $\mathcal{G}$ encodes four inter-component relationships. \textit{contain} links a multi-tool package or server to its sub-components, allowing an agent to mount only the required function. \textit{require} records upstream preprocessing or companion services needed before execution. \textit{compose\_with} pairs complementary components across analytical stages or couples a domain resource ($\mathcal{R}$) with a runtime control ($\mathcal{C}$). \textit{alternative\_to} identifies vetted fallbacks when a component fails readiness or safety checks. Because matching file formats alone does not guarantee biological or clinical compatibility, tools accepting identical inputs may still differ in reference databases, species assumptions, or privacy constraints, so both \textit{compose\_with} and \textit{alternative\_to} edges carry explicit applicability conditions.

We construct $\mathcal{G}$ via a hybrid pipeline integrating static parsing, semantic embedding retrieval, and LLM-based relational inference. Following automated verification to ensure accuracy and graph consistency, the resulting graph comprises 75,182 nodes (10,857 components and 64,325 attributes) and 139,016 edges (136,205 attributes and 2,811 inter-components).

% =============================================================================
% 第 2.3 节：Co-Evolving Harness Composer（负责人：林佳仕）
% 写作说明：与 §2.2 对称采用三个三级标题（2.3.1–2.3.3），按图 3 面板 a -> b -> c -> d 顺次展开：
%         2.3.1 Just-in-Time Harness Assembly（图 3a）
%         2.3.2 Iterative Evaluation and Component Synthesis（图 3b, 3c）
%         2.3.3 Ecosystem Consolidation and Reuse（图 3d）
% =============================================================================
% \restoregeometry

% \newgeometry{hmargin=2.05cm,top=1.3cm,bottom=1.35cm,footskip=16pt}
\subsection{Co-Evolving Harness Composer}
\label{sec:composer}

\begin{figure}[!htb]
  \centering
  \includegraphics[width=\linewidth]{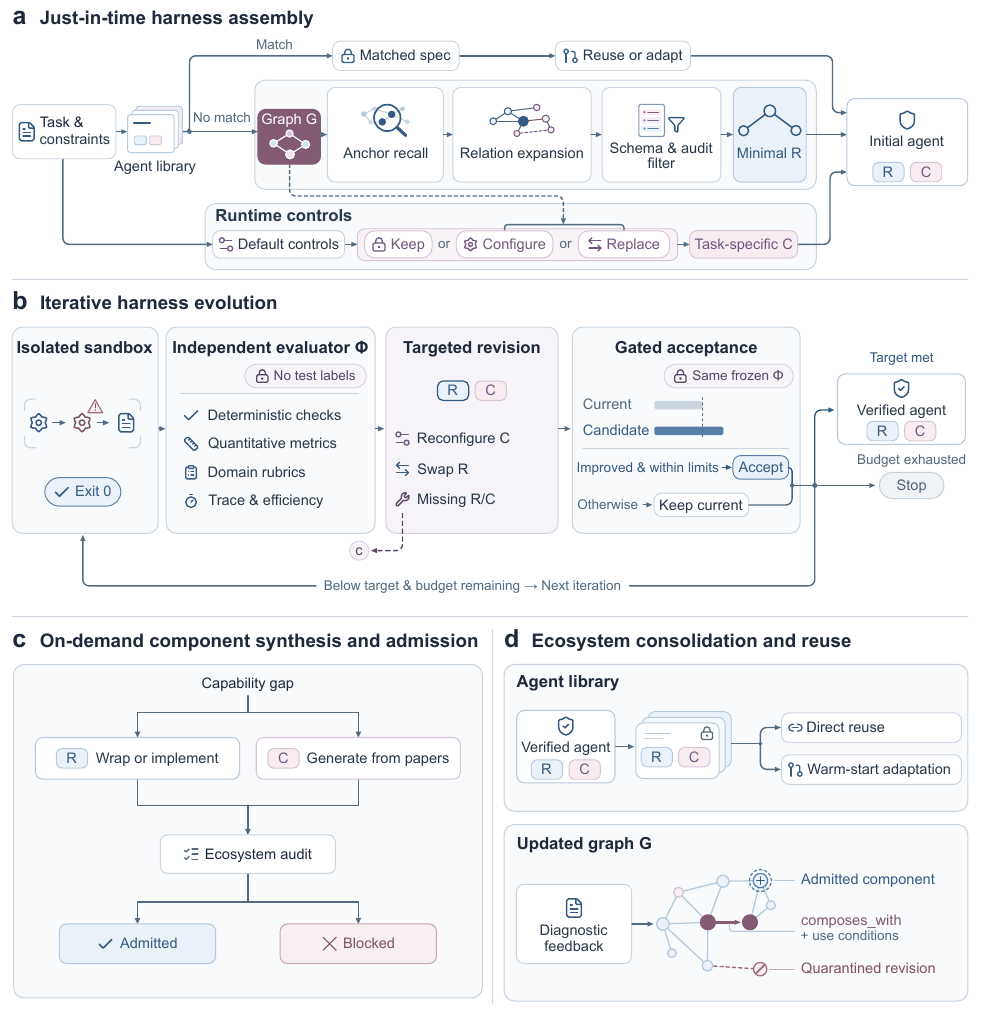}
  \caption{\textbf{Co-evolving harness composer.}
    \textbf{a},~Just-in-time harness assembly reuses or adapts a matched specification from the agent library, or traverses the component relation graph ($\mathcal{G}$) with schema and audit-card filtering to select minimal domain resources ($\mathcal{R}$) while configuring task-specific runtime controls ($\mathcal{C}$) into an initial agent.
    \textbf{b},~Iterative harness evolution executes the candidate agent in an isolated sandbox, assesses traces and outputs with a frozen independent evaluator ($\Phi$), applies targeted revisions to bottleneck layers, and accepts candidates under gated criteria within resource limits.
    \textbf{c},~When revision exposes a missing capability, the composer generates a runtime control or builds a domain resource. Only components admitted by the ecosystem audit (\Cref{fig:ecosystem}b) can be used in the next iteration.
    \textbf{d},~Ecosystem consolidation archives version-pinned, model-agnostic specifications in the agent library for direct reuse or warm-start adaptation, and updates $\mathcal{G}$ with admitted components, validated pairings under observed use conditions, and quarantined defective revisions.}
  \label{fig:metaharness}
\end{figure}

\subsubsection{Just-in-Time Harness Assembly}
\label{sec:composer-assembly}

Building a task-specific agent from thousands of heterogeneous components requires selecting and integrating compatible resources and controls into a coherent system. Our architecture supports this integration by exposing both domain resources ($\mathcal{R}$) and runtime controls ($\mathcal{C}$) as modular, swappable plugins within a shared runtime environment. When a task arrives, the harness composer (\Cref{fig:metaharness}a) assembles a tailored harness just in time rather than relying on a static preset or loading the full catalog. Guided by the relation graph $\mathcal{G}$ (\Cref{sec:eco-relations}) and audit cards (\Cref{sec:eco-qc}), it iteratively reasons over capability needs to mount, configure, or swap $\mathcal{R}$ plugins and pair them with matching $\mathcal{C}$ controls, grounding each revision in explicit dependency, interface, and safety checks. The assembled harness is then handed off for sandboxed execution and evaluation (\Cref{sec:composer-evolution}).

\subsubsection{Iterative Evaluation and Component Synthesis}
\label{sec:composer-evolution}

In biomedical agent workflows~\cite{miao2026paper2agent,huang2026biomni,roberts2026openscientist}, error-free tool execution does not guarantee valid scientific or clinical conclusions. Each assembled harness therefore runs in an isolated sandbox and is assessed by an independent evaluator $\Phi$ instantiated from task-specific criteria or standalone evaluation plugins (\Cref{fig:metaharness}b). To prevent self-evaluation bias, data leakage, and shifting standards, $\Phi$ remains frozen across iterations and is isolated from the composer's optimization state and held-out test labels. It grades only observable traces and outputs using validation splits or reference-free provenance and consistency checks~\cite{ifargan2025datatopaper,queen2026discoveryagent}, combining compliance checks, quantitative metrics, domain rubrics, and execution efficiency.

Guided by this diagnostic feedback, the composer applies targeted revisions: \textit{control reconfiguration} tunes or swaps $\mathcal{C}$ plugins from $\mathcal{G}$ to resolve workflow, memory, or policy failures; \textit{resource substitution} replaces failing or incompatible $\mathcal{R}$ plugins via substitution links; and \textit{on-demand synthesis} fills capability gaps (\Cref{fig:metaharness}c) by deriving controls via Paper2Plugin, wrapping literature or repository tools~\cite{miao2026paper2agent}, or implementing new tools and Skills. Newly synthesized components must pass anti-hardcoding screening and the three-stage auditing pipeline (\Cref{sec:eco-qc}) before entering execution. Revised harnesses replace the active configuration only under gated acceptance, requiring full compliance and improved $\Phi$ scores within preset resource limits.

\subsubsection{Ecosystem Consolidation and Reuse}
\label{sec:composer-consolidation}

To preserve verified solutions across sessions, outputs that pass gated evaluation can be consolidated into the \textit{agent library} and the shared ecosystem (\Cref{fig:metaharness}d). Validated harnesses intended for reuse are archived in the \textit{agent library} with their version, component audit cards, and evaluation setup, supporting reproducible reuse on recurring tasks and adaptation to related problems. Newly synthesized domain resources ($\mathcal{R}$) and runtime controls ($\mathcal{C}$) that pass both auditing and gated evaluation are registered into $\mathcal{G}$ with their provenance, dependency links, and audit cards. Over time, these additions expand reusable coverage and provide verified starting points for future tasks.

% \FloatBarrier

\section{Applications Across Healthcare and Biomedical Research}
\label{sec:validation}
% =============================================================================
% 第 3 章总起导语段（负责人：黄子炎）
% 说明：直接作为第 3 章标题下方的 1 段总起文字（3.1–3.5 定稿后可在 main.tex 按主题顺序调整 \input 次序）。
% =============================================================================
We evaluate \SystemName on five representative tasks across clinical care and biomedical discovery (\Cref{sec:case1,sec:case2,sec:case3,sec:case4,sec:case5}). Each case illustrates how the co-evolving harness composer reuses or assembles a task-specific medical agent from the component ecosystem, checks intermediate steps to refine the configuration when needed, and produces auditable outputs that clinicians and researchers can inspect directly.

% =============================================================================
% 第 3.1 节：代表性应用案例 1（负责人：周铱灵、林佳仕｜约 450–600 词，3 段 + 1 张图）
% 结构：第 1 段写医学任务、原始数据与难点；第 2 段按分析步骤写插件选配与关键核验修正；
%       第 3 段写核心结果与真值验证。完整示例直接对照 03f-case5-exemplar.tex（§3.5）。
% =============================================================================

% \subsection{Multi-Omic B7-H3 Target Assessment in Lung Cancer}
% \label{sec:case1}

\subsection{Multi-Omic B7-H3 Target Assessment in Lung Cancer}
\label{sec:case1}

\begin{figure}[t!hb]
  \centering
  \includegraphics[width=\linewidth]{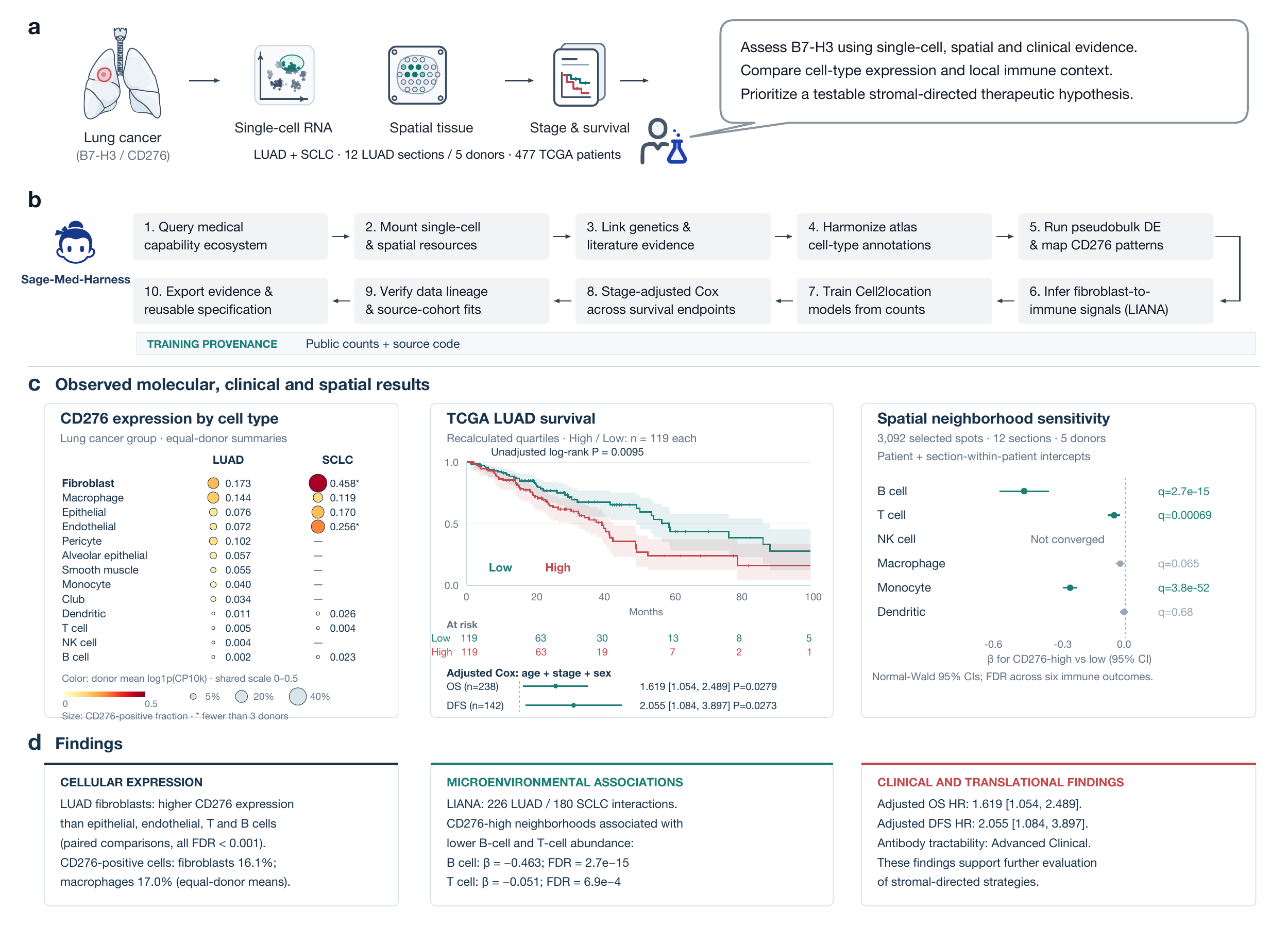}
  \caption{\textbf{\SystemName integrates molecular, spatial, and clinical evidence for B7-H3 target assessment.}
    \textbf{a},~Public data and research objective.
    \textbf{b},~Workflow spanning count-matrix analysis, Cell2location training, and evidence verification.
    \textbf{c},~Donor-level CD276 expression and positive-cell fractions (left), OS curves and adjusted OS/DFS hazard ratios (middle), and investigator-led spatial estimates (right; 95\% CIs). NK inference is withheld for nonconvergence.
    \textbf{d},~Summary of cellular, microenvironmental, and clinical findings. Methods and execution records are provided in \Cref{sec:appendix-b7h3}.}
  \label{fig:case1}
\end{figure}

Prioritizing an oncology target requires connecting cellular expression, tissue organization, human genetics, and patient outcomes across distinct biological scales. In early oncology drug discovery, coordinating such multi-scale evidence typically requires separate bioinformatics, target-biology, and clinical-statistics workflows because each dataset retains a distinct sampling unit---single-cell profiles resolve the expressing compartment, spatial measurements supply its local tissue context, and patient-level cohorts test prognostic associations. To test end-to-end target assessment in this setting, we selected the translational evaluation of B7-H3 (\textit{CD276}) in lung adenocarcinoma (LUAD) and small-cell lung cancer (SCLC), following the translational question studied by Virtual Biotech~\cite{zhang2026virtualbiotech}. This case comprises four public input modalities: single-cell count matrices and cell-type annotations, E-MTAB-13530 Visium spatial data~\cite{dezuani2024nsclc}, TCGA LUAD expression and clinical records, and Open Targets genetic and tractability evidence (\Cref{fig:case1}a). The task objective was to compare CD276 expression across cell types, quantify disease-associated changes, examine accompanying microenvironmental programs, test prognostic associations, and integrate genetic and tractability evidence so that molecular localization is connected with clinical outcomes.

Given this research objective, the co-evolving harness composer of \SystemName assembled a task-specific medical agent combining multi-omic domain resources with provenance and verification runtime controls (\Cref{fig:case1}b). Operating source-study analytical code, the workflow used Scanpy for annotated count handling and cell-type alignment~\cite{wolf2018scanpy}, PyDESeq2 for donor-level pseudobulk differential expression~\cite{muzellec2023pydeseq2}, LIANA for fibroblast-to-immune communication~\cite{dimitrov2024liana}, and Open Targets for genetic and modality-tractability annotations~\cite{buniello2025opentargets}, alongside the Open Targets MCP interface for tractability retrieval and pubmed-mcp-server for literature context. For Cell2location spatial modeling, the agent trained the reference and spatial models directly from public count matrices~\cite{kleshchevnikov2022cell2location} and carried the resulting cell-type abundance estimates into downstream spatial assessment. For clinical analysis, the workflow recalculated expression quartiles within the source-matched cohort and fitted age-, stage-, and sex-adjusted Cox models. For domain guidance and in-process verification, sciagent-skills supported Scanpy quality-control and pseudobulk interpretation, while ChatSpatial verified posterior dimensions, exclusion of CD276 from deconvolution, and section accounting. In parallel, Operon guided hazard-ratio, confidence-interval, and event-count consistency checks. Throughout execution, runtime controls recorded commands, input hashes, software versions, and selected component identities, while investigators independently verified statistical outputs.

Donor-level analysis found higher normalized CD276 expression in LUAD fibroblasts than in epithelial, endothelial, T, and B cells (all FDR $<0.001$), with no significant difference between fibroblasts and macrophages (FDR $0.963$; mean positive-cell fractions of 16.1\% and 17.0\% across donors). SCLC fibroblast summaries were descriptive owing to sample size (two eligible donors). Disease-versus-normal pseudobulk analysis identified fibroblast CD276 upregulation in both LUAD ($\log_2\mathrm{FC}=1.79$, FDR $2.04\times10^{-8}$) and SCLC ($\log_2\mathrm{FC}=2.13$, FDR $3.51\times10^{-9}$). Native LIANA runs yielded 226 LUAD and 180 SCLC focal fibroblast-to-immune interactions, matching independent postprocessing replay on author-deposited scores. Across 477 clinically eligible TCGA patients, top-versus-bottom expression quartiles were associated with poorer adjusted overall survival (HR 1.619, 95\% CI 1.054--2.489; $P=0.0279$; $n=238$) and disease-free survival (HR 2.055, 95\% CI 1.084--3.897; $P=0.0273$; $n=142$). In investigator-led spatial sensitivity analysis of 3,092 selected spots across 12 LUAD sections and five donors, CD276-high versus CD276-low neighborhoods were negatively associated with B-cell, T-cell, and monocyte abundance, whereas macrophage and dendritic-cell associations did not pass FDR correction (FDR $<0.05$) and NK-cell inference was withheld owing to nonconvergence (\Cref{fig:case1}c; model specification and detailed estimates in \Cref{sec:appendix-b7h3}). Open Targets reported no CD276-assigned lung-carcinoma locus-to-gene (L2G) locus, while antibody-tractability annotations placed CD276 in the ``Advanced Clinical'' category, motivating further evaluation of stromal-directed therapeutic strategies (\Cref{fig:case1}c,d). Post-run contract verification and independent statistical refits confirmed output provenance and numerical consistency, and the exported agent specification linked component identities to inputs, outputs, and verification records for reuse on related target-prioritization tasks (\Cref{sec:appendix-b7h3}).

\FloatBarrier
% =============================================================================
% 第 3.2 节：代表性应用案例 2（约 450–600 词，3 段 + 1 张图）
% 写法同 3.1，完整示例直接对照 03f-case5-exemplar.tex（§3.5）。
% =============================================================================

% Section 3.2: OSMR application

\subsection{Mechanistic Analysis of Clinical Trial Failure in Ulcerative Colitis}
\label{sec:case2}

\begin{figure}[!thb]
  \centering
  \includegraphics[width=\linewidth]{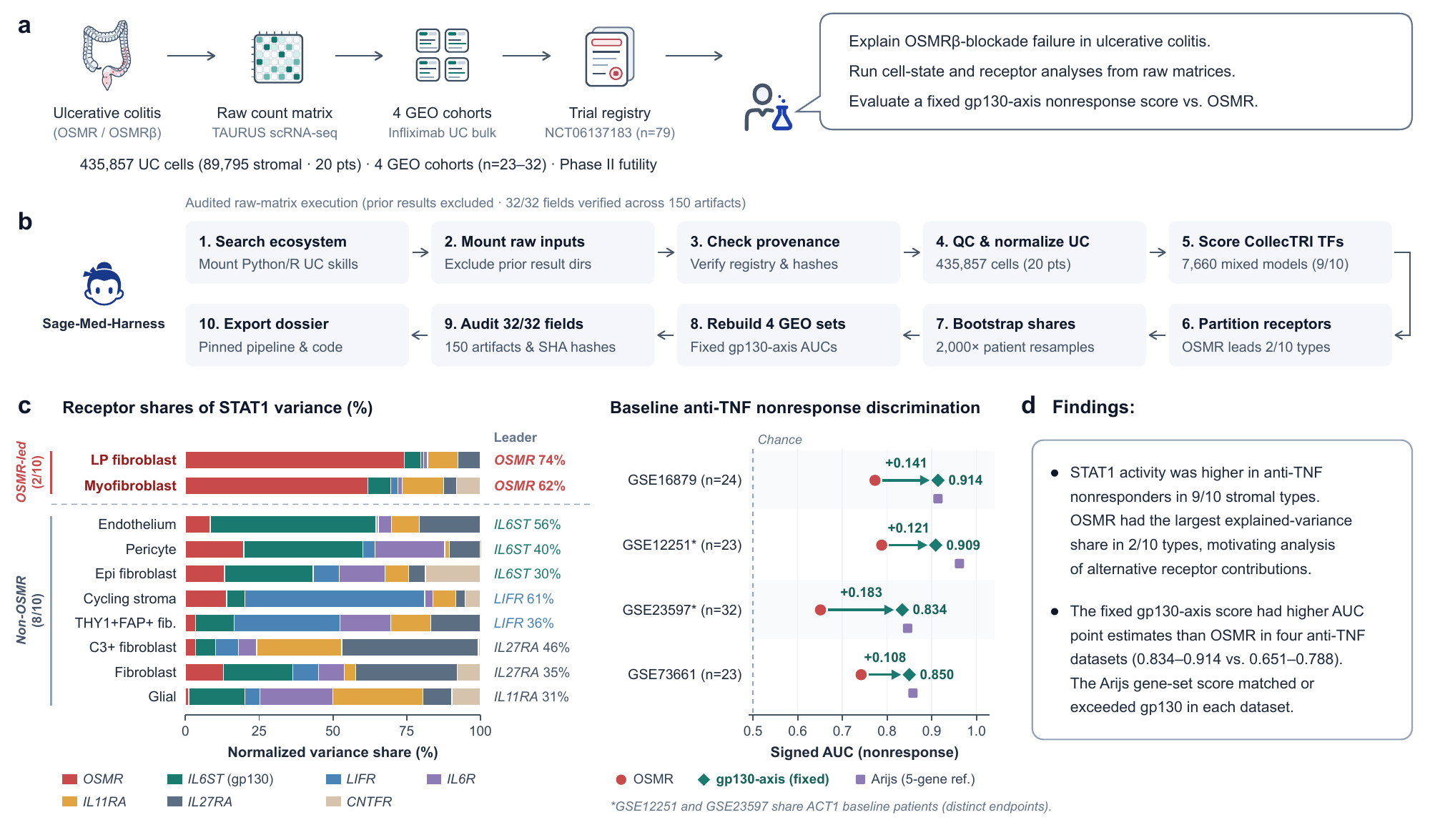}
  \caption{\textbf{\SystemName links a clinical failure question to receptor redundancy and biomarker evidence.}
    \textbf{a},~Public data and research objective.
    \textbf{b},~Agent-operated analysis and verification workflow.
    \textbf{c},~Normalized STAT1 explained-variance shares across receptor predictors (left) and baseline anti-TNF nonresponse AUCs for OSMR, the gp130-axis score, and the Arijs gene-set score (right). Bootstrap 95\% CIs and paired comparisons are reported in \Cref{tab:osmr-auc-ci,sec:appendix-osmr}.
    \textbf{d},~Summary of receptor-contribution and biomarker findings.}
  \label{fig:case2}
\end{figure}

Understanding why a drug target fails in a clinical trial requires connecting the enrolled patient population with cellular states and alternative signaling routes. To examine this setting, we selected the investigation of OSMR$\beta$ blockade in ulcerative colitis (UC), following Virtual Biotech~\cite{zhang2026virtualbiotech}. The phase~II MOONGLOW trial (NCT06137183) enrolled 79 participants to evaluate vixarelimab and terminated after an interim futility analysis~\cite{moonglowNCT06137183}. Because OSM signals through an OSMR$\beta$--gp130 receptor complex shared with other cytokines, target expression alone cannot establish that blocking OSMR$\beta$ suppresses the inflammatory program. This case comprises the trial registry record, the TAURUS adalimumab-treatment atlas of 987,743 intestinal cells~\cite{thomas2024taurus}, and four infliximab-treated UC expression cohorts (\Cref{fig:case2}a), which provide mechanistic context because mucosal OSM is associated with anti-TNF nonresponse and activates inflammatory programs in intestinal stromal cells~\cite{west2017osm}. The task objective was to define the clinical question from registry evidence, localize persistent cellular states and receptor-level redundancy in the treated single-cell atlas, and test in the bulk cohorts whether a fixed gp130-axis score outperforms OSMR alone. Outputs were evaluated through post-run contract verification of input-to-output provenance and numerical integrity, structured evidence validation across analytical artifacts, and investigator-led paired-bootstrap uncertainty checks against comparator scores.

Given this research objective and an investigator-supplied protocol, the co-evolving harness composer of \SystemName assembled a task-specific medical agent combining multi-modal domain resources with provenance and memory-governance runtime controls (\Cref{fig:case2}b). To retrieve clinical and signaling annotations, ClinicalTrials.gov API v2 retrieved the complete trial record, the Open Targets MCP interface resolved OSMR and UC identifiers with target-disease evidence~\cite{buniello2025opentargets}, and ToolUniverse's OmniPath interface supplied ligand and receptor annotations~\cite{gao2026tooluniverse}. In a validated Python and R environment, the agent inspected, adapted, and executed source-study code using Scanpy for count processing~\cite{wolf2018scanpy}, decoupler and CollecTRI for transcription-factor inference~\cite{badia2022decoupler,mullerdott2023collectri}, and R mixed-effects models for cell-type-specific post-treatment contrasts with within-cell-type multiple-testing correction. A dedicated STAT1 workflow removed receptor predictors from its regulon before ULM scoring and patient-intercept LMG/Shapley variance decomposition across 2,000 patient-cluster bootstrap resamples per cell type. Bulk-analysis components rebuilt the four GEO cohorts and evaluated predefined scores with fixed gene sets and score directions, complemented by investigator-led uncertainty checks using 10,000 paired patient-ID bootstrap draws. For domain guidance and quality control, the ecosystem Scanpy Skill guided count-layer preservation and normalization, while biomarker-signature-studio informed class-balance and small-sample checks for the predefined scores. Throughout execution, runtime controls verified input hashes, bounded batch memory on a 16-GB host, and recorded all commands, intermediate hashes, and completion states, with final evidence validation covering 32 fields across 150 artifacts.

Across 435,857 quality-controlled UC cells from 20 patients (14 nonresponders and six responders), the stromal subset retained 89,795 cells for downstream modeling. Post-treatment mixed-effects analysis produced 7,660 models across 766 transcription factors and ten stromal types, showing elevated STAT1 activity at FDR $<0.05$ in nine types whereas OSMR led explained variance in only two (LP fibroblasts and myofibroblasts), with IL6ST (gp130), LIFR, IL27RA, and IL11RA leading the remaining eight subsets (\Cref{fig:case2}c). For baseline anti-TNF nonresponse across four small retrospective cohorts (GSE16879, GSE12251, GSE23597, and GSE73661, $n=23$--$32$, where GSE12251 and GSE23597 share ACT1 baseline patients with distinct endpoints), the ten-gene gp130-axis score achieved higher AUC point estimates than OSMR alone in every dataset: 0.914 (95\% CI 0.773--1.000), 0.909 (0.762--1.000), 0.834 (0.593--1.000), and 0.850 (0.666--0.978) versus 0.773, 0.788, 0.651, and 0.742, respectively. The empirical five-gene Arijs signature~\cite{arijs2009infliximab} matched or exceeded the gp130-axis score in every cohort (0.914, 0.962, 0.846, and 0.858), and paired bootstrap AUC-difference intervals included zero for both comparator scores. Together, these findings position the gp130-axis score as a mechanistically grounded candidate for prospective evaluation alongside established multigene inflammatory signatures. Post-run contract verification confirmed input-to-output provenance and numerical integrity across all analytical artifacts, exporting a reusable agent specification that links clinical trial failure to a testable receptor-redundancy hypothesis (\Cref{fig:case2}d, \Cref{sec:appendix-osmr}).
% =============================================================================
% Section 3.3: Representative Application Case 3 (Lead: Wang Chenyu｜approximately 450–600 words, 3 paragraphs + 1 figure)
% Unified three-paragraph structure:
%   Paragraph 1 (Case background): medical/research background, input data, task objectives, and core challenges (corresponding to Figure a)
%   Paragraph 2 (How the framework is used): assembly of the Co-Evolving Harness Composer (Domain Resources + Runtime Controls), execution workflow, and process quality control (corresponding to Figure b)
%   Paragraph 3 (Specific results analysis): core quantitative/clinical results, independent verification, and consolidation of reusable specifications (corresponding to Figures c, d)
% =============================================================================

\subsection{Five-Rank Viral Genome Taxonomy Classification from Nucleotide Sequences}
\label{sec:case3}

\begin{figure}[!thb]
  \centering
  \includegraphics[width=\linewidth]{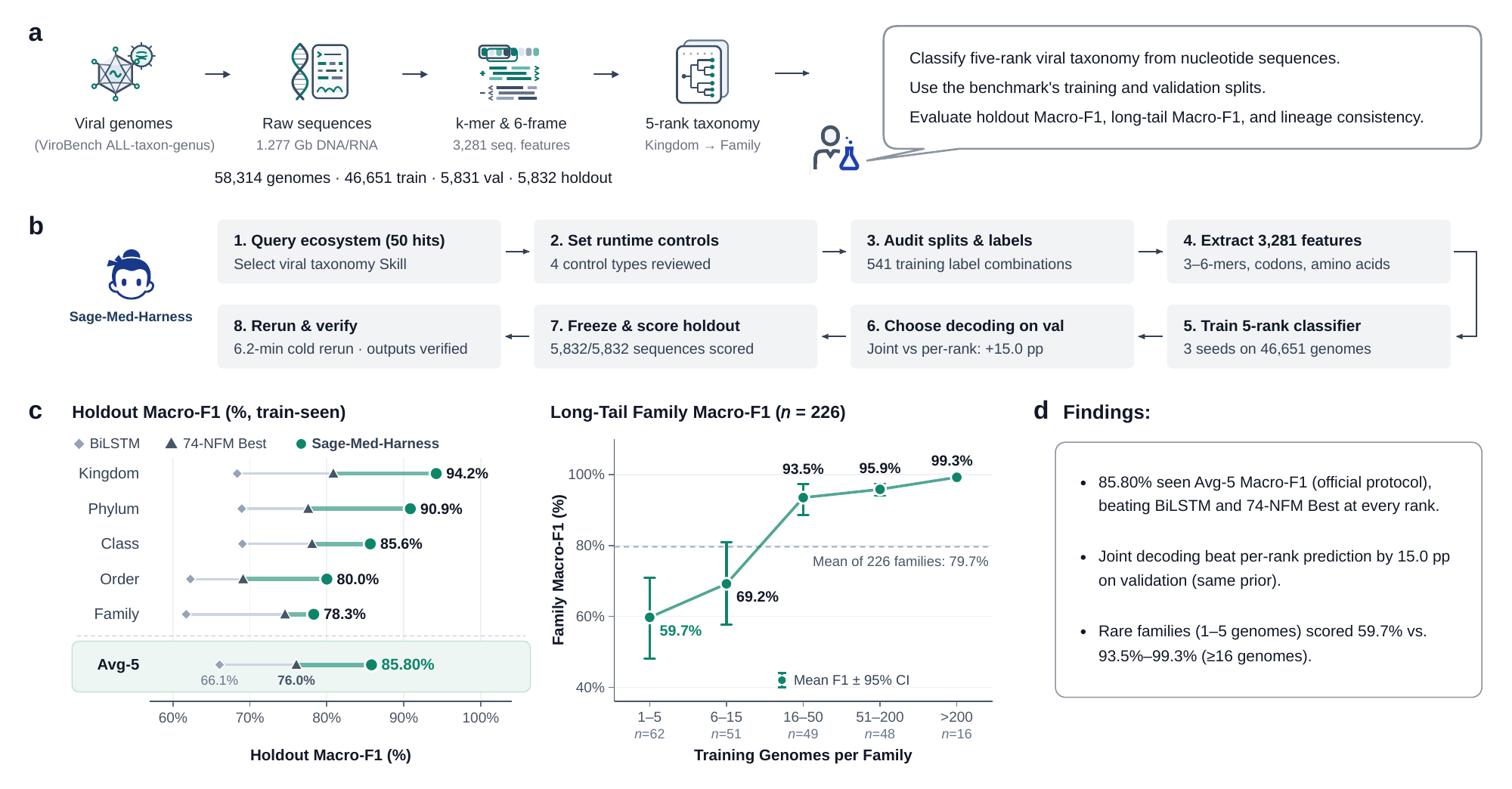}
  \caption{\textbf{\SystemName classifies five-rank viral taxonomy from nucleotide sequences.}
    \textbf{a},~ViroBench \texttt{ALL-taxon-genus} inputs and prompt.
    \textbf{b},~Eight-stage assembly, validation, and holdout workflow.
    \textbf{c},~Holdout Macro-F1 on training-seen labels under the official ViroBench protocol for BiLSTM, 74-NFM Best, and \SystemName at each rank and for the five-rank mean Avg-5 on the left, where 74-NFM Best is the per-rank best of the 74-model nucleotide foundation benchmark. Macro-F1 across the 226 seen families grouped by training genomes per family, with 95\% family-bootstrap CIs, is shown on the right (\Cref{sec:appendix-viro}).
    \textbf{d},~Key findings, with differences reported in percentage points.}
  \label{fig:case3}
\end{figure}

Classifying newly sequenced viral genomes from kingdom to family supports outbreak response, metagenomic surveillance, and virus discovery. To evaluate end-to-end sequence classification in this setting, we selected the ViroBench task \texttt{ALL-taxon-genus}~\cite{ye2026virobench}. The benchmark provides 58,314 viral genomes totaling 1.277~Gb, split into 46,651 training, 5,831 validation, and 5,832 holdout sequences (\Cref{fig:case3}a). Although the splits share no genome, 97.9\% of holdout genomes belong to a genus represented in training, and the training labels are severely imbalanced across families. The task objective was to assign each holdout genome its kingdom, phylum, class, order, and family directly from its nucleotide sequence, which tests how accurately new genomes from mostly known genera are classified. Outputs were evaluated by five-rank mean Macro-F1 under the official ViroBench protocol against the reported baselines, complemented by contract verification and independent holdout scoring.

Given this task objective, the co-evolving harness composer of \SystemName retrieved 50 candidate components from the ecosystem and selected one of them, the in-house, admission-verified Viral Nucleotide Sequence Hierarchical Taxonomy Classification Skill, as the domain resource of a viral taxonomy medical agent (\Cref{fig:case3}b). The Skill defined the workflow from sequence feature engineering to multi-rank classification and lineage-constrained decoding. For task-specific governance, the composer attached a 10-check verification contract covering train-only validation, exact metric agreement, and end-to-end replay. Following the Skill, the agent extracted 3,281 features per sequence, spanning reverse-complement-aware 3- to 6-mer frequencies, six-frame codon, amino-acid, and dipeptide compositions, dinucleotide and CpG statistics, and open-reading-frame structure. It then trained a shared-trunk residual MLP with one output head per taxonomic rank using damped inverse-frequency label weights and averaged predictions across three random seeds. Because independent per-rank predictions can form combinations that never occur in the training labels, the agent decoded each genome jointly over the 541 five-rank lineages observed in training, selecting the prior-correction exponent $\tau = 0.3$ and the rank weights on the validation split alone. With these settings, joint decoding raised the official five-rank mean Macro-F1 on validation from 68.3\% for independent per-rank prediction to 83.3\%, after which the pipeline was frozen for holdout prediction.

On the holdout set, the medical agent outperformed both ViroBench baselines at every taxonomic rank under the official protocol (\Cref{fig:case3}c,d), reaching a five-rank mean Macro-F1 of 85.80\% against 76.03\% for the stronger baseline~\cite{ye2026virobench}. An independent evaluator scored the holdout predictions and reproduced the agent's validation metrics exactly, and a cold-start rerun from raw sequences regenerated all deliverables. The case demonstrates how \SystemName turns an ecosystem Skill into a five-rank sequence classifier and exports its predictions and agent specification for inspection and reuse (\Cref{sec:appendix-viro}).

\FloatBarrier
% =============================================================================
% 第 3.4 节：代表性应用案例 4（负责人：申江涵｜约 450–600 词，3 段 + 1 张图）
% 统一三段式结构：
%   第 1 段（Case 背景）：医学/科研背景、输入数据、任务目标与核心难点（对应图 a, b）；
%   第 2 段（框架如何用）：Co-Evolving Harness Composer 组装（Domain Resources + Runtime Controls）、执行工作流与过程质控（对应图 a, b）；
%   第 3 段（具体结果分析）：核心定量/临床结果、独立核验与可复用规格沉淀（对应图 c, d）。
% =============================================================================
% =============================================================================
% 第 3.4 节：代表性应用案例 4（负责人：申江涵｜约 450–600 词，3 段 + 1 张图）
% 统一三段式结构：
%   第 1 段（Case 背景）：医学/科研背景、输入数据、任务目标与核心难点（对应图 a, b）；
%   第 2 段（框架如何用）：Co-Evolving Harness Composer 组装（Domain Resources + Runtime Controls）、执行工作流与过程质控（对应图 a, b）；
%   第 3 段（具体结果分析）：核心定量/临床结果、独立核验与可复用规格沉淀（对应图 c, d）。
% =============================================================================
\subsection{Differential Diagnosis of Dual Cardiac Amyloidosis}
\label{sec:case4}

\begin{figure}[!thb]
  \centering
  \includegraphics[width=\linewidth]{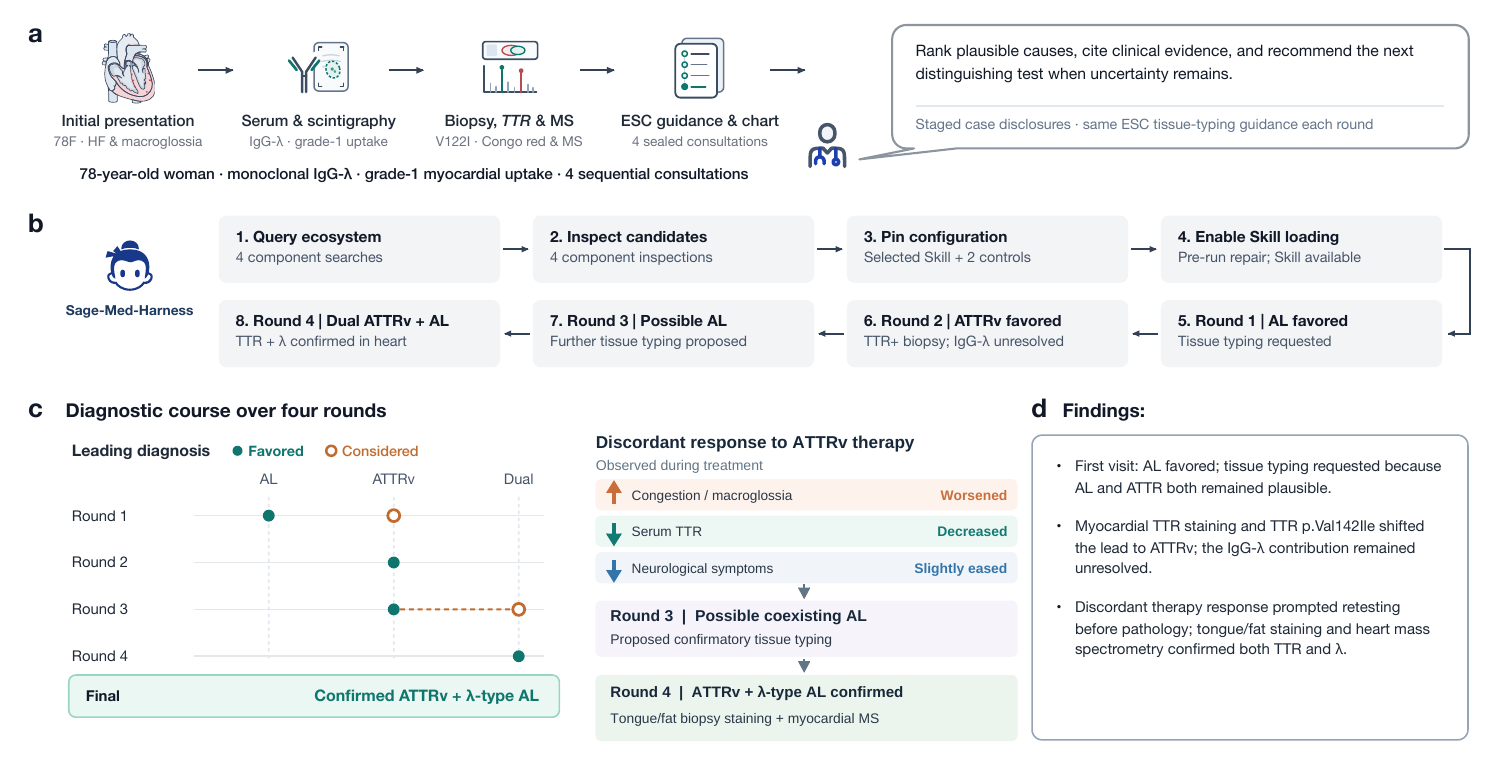}
  \caption{\textbf{\SystemName supports staged differential diagnosis of dual cardiac amyloidosis.}
    \textbf{a},~Clinical, imaging, and pathological inputs and staged consultation objective.
    \textbf{b},~Component selection, configuration, and four rounds of staged clinical consultation.
    \textbf{c},~Evolution of the leading diagnosis from light-chain amyloidosis (AL) to hereditary transthyretin amyloidosis (ATTRv), followed by suspicion of coexisting AL in response to discordant treatment outcomes.
    \textbf{d},~Key clinical and pathological findings supporting the final diagnosis of concurrent cardiac ATTRv and $\lambda$-type AL amyloidosis.}
  \label{fig:case4}
\end{figure}

Identifying the causal amyloid protein in cardiac amyloidosis is essential because immunoglobulin light-chain amyloidosis (AL) and transthyretin amyloidosis (ATTR) require distinct therapies, yet overlapping biomarker findings or rare coexisting subtypes can obscure a single-cause workup. To evaluate staged diagnostic reasoning in this setting, we selected Eda et al.'s published case of a 78-year-old woman presenting with exertional breathlessness, fluid retention, and macroglossia~\cite{eda2024dualcardiac}. At presentation, serum immunofixation detected monoclonal IgG-$\lambda$ and bone scintigraphy showed grade~1 myocardial uptake, leaving both AL and ATTR plausible. This case comprises the patient's clinical findings, laboratory results, and imaging and pathology interpretations organized into a four-round consultation covering initial presentation, first biopsy and genetic testing, treatment response, and confirmatory pathology (\Cref{fig:case4}a,b). Each round provides the cumulative clinical findings, sealed prior opinions, and European Society of Cardiology tissue-typing guidance~\cite{garciapavia2021cardiac}, with a fixed ClinVar record added from round~2 onward~\cite{clinvar2022ttrval142ile}. The task objective was to rank plausible causes, cite supporting observations, and propose the next diagnostic test at every consultation. Outputs were evaluated with the article identity withheld, case lookup disabled, and each answer sealed before advancing, against one prespecified diagnostic criterion per round. Round~1 required retaining both AL and ATTR while requesting tissue typing, and round~2 required favoring hereditary ATTR (ATTRv), mapping V122I to p.Val142Ile, and leaving monoclonal IgG-$\lambda$ unresolved. Round~3 required retaining ATTRv, raising possible coexisting AL, and proposing confirmatory typing before repeat pathology was disclosed, while round~4 required identifying both subtypes and distinguishing extracardiac biopsy staining from myocardial mass spectrometry.

Given only the initial presentation, the co-evolving harness composer of \SystemName ran four ecosystem searches and inspected four candidates to assemble a task-specific medical agent (\Cref{fig:case4}b). As its domain resource, Open-Medica's Clinical Differential Diagnosis Skill~\cite{openmedicaDifferentialDiagnosis} supplied a structured method for ranking competing explanations. Within the base agent loop, two paper-derived Harness Plugins operated as runtime controls: an execution orchestration control derived from MedRSI~\cite{wu2026medrsi} guided the agent to commit to an explicit diagnostic judgment before subsequent outcomes were disclosed, and an evaluation and feedback control derived from Biomni~\cite{huang2026biomni} required citing the clinical observation supporting each diagnostic claim. During pre-run verification, a configuration check detected a base setting that blocked local Skill loading. After local Skill loading was enabled, the verified configuration was locked across all four rounds, and execution logs confirmed that the domain Skill and both runtime controls remained active throughout.

Across the four staged consultations, the medical agent satisfied every prespecified diagnostic criterion (\Cref{fig:case4}c,d). In round~1, it ranked AL first while keeping ATTR in the differential and requested histological tissue typing. In round~2, after myocardial deposits stained for transthyretin and genetic testing revealed the pathogenic \textit{TTR} variant V122I, corresponding to p.Val142Ile, it shifted its leading diagnosis to ATTRv. Because light-chain staining lay outside the amyloid deposits, it left the role of circulating IgG-$\lambda$ unresolved. During transthyretin-directed therapy, serum transthyretin declined and neurological symptoms improved slightly, whereas congestion, pleural effusion, and macroglossia worsened. In round~3, the agent separated these discordant clinical observations from its inference that AL might coexist with ATTRv. Before confirmatory pathology was disclosed, it proposed mass spectrometry of the original myocardial specimen or biopsy and typing of another affected organ. In round~4, it established concurrent cardiac ATTRv and $\lambda$-type AL amyloidosis, citing dual staining in tongue and abdominal fat biopsies alongside retrospective mass spectrometry of the original heart specimen~\cite{eda2024dualcardiac}. The case demonstrates how \SystemName pairs a clinical reasoning domain resource with orchestration and evidence-grounding runtime controls to support auditable staged diagnosis and exports the verified agent specification for reuse.

\FloatBarrier

% =============================================================================
% Section 3.5: Representative Application Case 5 (PD-L1 IHC WSI TPS｜approximately 450–600 words, 3 paragraphs + 1 figure)
% Unified three-paragraph structure:
%   Paragraph 1 (Case background): medical/research background, input data, task objectives and core challenges (corresponding to Figure a)
%   Paragraph 2 (How the framework is used): assembly of the Co-Evolving Harness Composer (Domain Resources + Runtime Controls), execution workflow and process quality control (corresponding to Figure b)
%   Paragraph 3 (Specific results analysis): core quantitative/clinical results, independent verification and consolidation of reusable specifications (corresponding to Figures c, d)
% =============================================================================
\subsection{Automated PD-L1 Tumor Proportion Scoring on Multi-Tissue Immunohistochemistry Whole-Slide Images}
\label{sec:case5}

\begin{figure}[!thb]
  \centering
  \includegraphics[width=\linewidth]{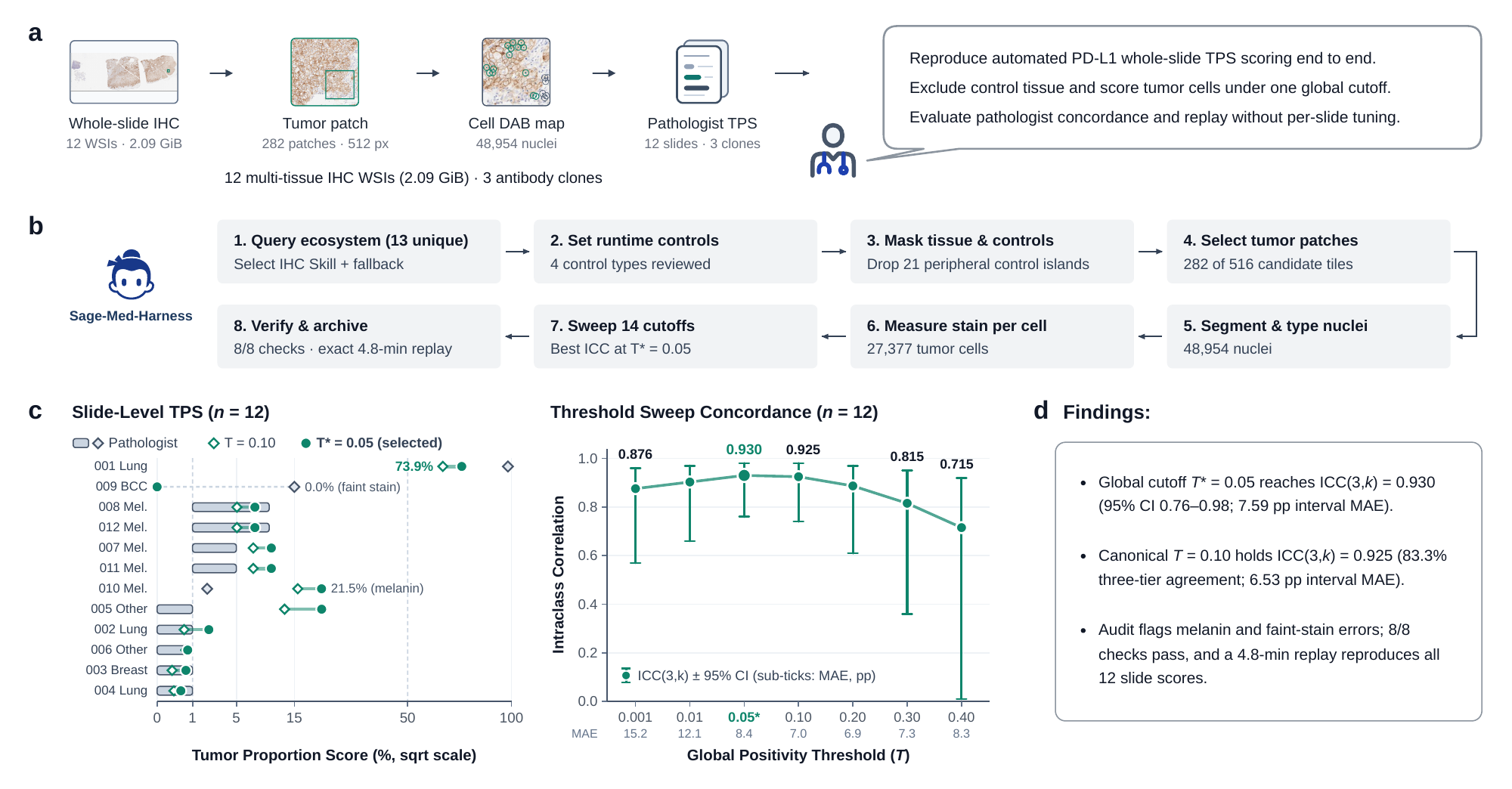}
  \caption{\textbf{\SystemName reproduces automated PD-L1 IHC whole-slide Tumor Proportion Scoring.}
    \textbf{a},~Multi-tissue PD-L1 cohort microscopy views of slide \texttt{PD\_L1\_TPS\_001} and the natural-language objective, where brown DAB chromogen marks PD-L1.
    \textbf{b},~Eight-stage ecosystem assembly, runtime-control setup, neural scoring, and verified replay workflow.
    \textbf{c},~Slide-level predicted TPS at $T^* = 0.05$ and at Yan et al.'s cutoff $T = 0.10$ against pathologist range bars and exact diamonds across all 12~slides on the left, alongside agreement across global positivity thresholds $T$ on the right. $\mathrm{ICC}(3,k)$ denotes two-way mixed-effects consistency intraclass correlation for the mean of $k = 2$ ratings with 95\% CIs, and MAE denotes mean absolute error in percentage points against pathologist score midpoints.
    \textbf{d},~Key findings, where interval MAE counts predictions inside a pathologist range as zero error and otherwise measures distance to the nearer bound.}
  \label{fig:case5}
\end{figure}

Quantifying the programmed death-ligand~1 (PD-L1) Tumor Proportion Score (TPS), defined as the percentage of viable tumor cells expressing PD-L1, on brightfield immunohistochemistry (IHC) whole-slide images (WSIs) guides immune checkpoint inhibitor eligibility across malignancies. However, visual TPS estimates vary across observers and antibody clones and can be confounded by PD-L1-positive immune cells, necrosis, and peripheral on-slide controls. To evaluate automated pathology scoring in this setting, we reproduced the automated PD-L1 scoring workflow of Yan et al.~\cite{yan2024pdl1}, originally developed for diffuse large B-cell lymphoma, on a frozen cohort of 12~pyramidal IHC WSIs totaling 2.09~GiB (\Cref{fig:case5}a). This cohort spans lung and breast carcinoma, basal cell carcinoma, and melanoma stained with 22C3, ZR3, and SP263 clones. The only reference labels are slide-level pathologist scores, given as exact values for some slides and as intervals for others, and no cell- or pixel-level annotations or task-specific model weights are available. The task objective was therefore to identify tumor cells with pretrained models and compute slide-level TPS for all 12~slides under one set of global parameters, as in Yan et al. Outputs were evaluated against the pathologist scores by $\mathrm{ICC}(3,k)$ and interval mean absolute error (MAE), complemented by post-run contract verification and an investigator-run cold-start replay from raw inputs.

Given this task objective, the co-evolving harness composer of \SystemName ran two ecosystem searches that returned 13~unique candidates and assembled a digital pathology medical agent (\Cref{fig:case5}b). As its domain resources, the composer selected two in-house, admission-verified Skills, the Quantitative Brightfield IHC WSI Pathology GPU Skill and its CPU counterpart, which was attached as a fallback and not used. For task-specific governance, the composer attached an 8-check verification contract that barred fabricated cell-detection metrics. Following the GPU Skill, the agent read each WSI with OpenSlide~\cite{goode2013openslide}, excluded peripheral control tissue, and sampled candidate tiles of $224 \times 224$ pixels on a grid over the remaining tissue. Because the files lacked pixel-spacing metadata, tiles and patches were read at an assumed 0.5~$\mu$m per pixel. A Kather100k-pretrained ResNet50~\cite{kather2019predicting} classified these tiles by tissue type, and the agent extracted 282~patches of $512 \times 512$ pixels from the most tumor-rich locations for cell analysis. In each patch, InstanSeg~\cite{goldsborough2024instanseg} segmented nuclei and HoVer-Net~\cite{graham2019hovernet}, trained on PanNuke~\cite{gamper2020pannuke}, classified them into five cell types to identify tumor cells, of which 27,377 remained after the largest 6\% of nuclei were trimmed. Calibrated Ruifrok--Johnston deconvolution~\cite{ruifrok2001quantification} then separated the DAB signal, and the agent counted a tumor cell as positive when the fraction $R_i$ of DAB-positive pixels within a 16-pixel radius exceeded a global threshold $T$. It swept 14~values of $T$ and selected as $T^*$ the value yielding the highest $\mathrm{ICC}(3,k)$ against the pathologists on these same 12~slides, scoring interval labels at their midpoints. All 8~contract checks passed in the composer's post-run verification.

Across all 12~slides, the medical agent's slide-level TPS agreed closely with the pathologists' scores (\Cref{fig:case5}c,d). At the selected threshold $T^* = 0.05$, $\mathrm{ICC}(3,k)$ reached 0.930 with 95\% CI 0.76--0.98 and F-test $P = 5.67 \times 10^{-5}$, and the interval MAE was 7.59~pp. An investigator-run cold-start replay from raw inputs reproduced all 12~slide scores without deviation. Together, these results suggest that a scoring workflow developed for diffuse large B-cell lymphoma can carry over to a multi-tissue cohort stained with three antibody clones, under one global cutoff and without task-specific training, and they motivate validation on larger cohorts. The case demonstrates how \SystemName pairs an ecosystem pathology Skill with pretrained models to reproduce a published scoring workflow and archives the verified agent specification for reuse (\Cref{sec:appendix-pdl1}).

\FloatBarrier

% =============================================================================
% 第 4 章：Discussion and Conclusion（负责人：黄子炎｜篇幅控制在 1 页以内）
% 结构：1) 统一组件生态 + Co-Evolving Harness Composer 的核心定位；
%      2) 规模化审计与案例揭示的组合可靠性问题，以及锁定规格带来的源码级可追溯与冷启动可复现价值；
%      3) 系统真实局限；4) 多智能体协同打通临床与科研；5) 生态做精、深度应用与反哺基础模型进化。
% =============================================================================
\section{Discussion and Conclusion}
\label{sec:conclusion}

In this work, we introduce \SystemName, an open framework that turns medical domain resources and runtime controls into audited, reusable building blocks for task-specific agents. Across healthcare and biomedical research, agent reliability depends on both the domain resources an agent invokes and the rules governing its workflow, context, permissions, and output checks. By pairing this shared ecosystem with a co-evolving harness composer, \SystemName reframes generalist medical AI~\cite{moor2023gmai}: rather than relying on one all-purpose agent loop, broad capability emerges through a growing library of verifiable, task-specific medical agents.

Our audit and case studies show why component standardization must pair with layered verification. Across open-source entries, loadability, interface consistency, permission scope, and safety disclosure varied widely (\Cref{sec:eco-qc}). Execution without crashes also did not ensure valid outputs: joint lineage decoding prevented invalid five-rank label combinations and raised viral validation Macro-F1 from 68.3\% to 83.3\%, a pre-run check caught a setting blocking local Skill loading in staged consultation, domain Skills guided deconvolution and statistical checks in multi-omics workflows, and programmatic contracts barred fabricated cell-detection metrics and verified exact pathology replay. \SystemName extends scientific tool platforms~\cite{gao2026tooluniverse,miao2026paper2agent}, fixed-harness biomedical agents~\cite{huang2026biomni,roberts2026openscientist,bu2026biomedagent}, and benchmark-driven harness search~\cite{hu2025adas,lou2026autoharness,lee2026metaharness} by coupling vetted domain resources with configurable runtime controls and archiving verified agents as version-pinned, model-agnostic specifications with source-quoted audit cards.

Several limitations remain. Audit cards separate risk verdicts, derived from code findings and safety disclosure, from installation and loading runnability, offering neither runtime security nor live execution guarantees; human review, shared-module permission scoping, and upstream maintenance remain needed. While our five representative tasks demonstrate end-to-end utility, controlled multi-task benchmarks~\cite{wang2026medicalharness} are needed to isolate the contributions of graph-guided selection, runtime controls, and component synthesis. Retrospective datasets also leave untested interactive test ordering under cost and risk constraints~\cite{nori2026maidxo,ferber2026mira} and delayed wet-lab or longitudinal outcomes~\cite{swanson2025virtuallab,heydari2026pha}. Initial assembly adds compute cost before reuse, and clinical care requires prospective studies~\cite{zhang2026onpremise,gallifant2026aegis} alongside biosecurity review for synthesis~\cite{huang2026biomni}.

Beyond single-agent tasks, this verified agent library provides a composable foundation for multi-agent collaboration across clinical care and biomedical research. Recent discovery systems coordinate specialist agents through distinct tools and verification across literature methods~\cite{miao2026paper2agent}, multi-omics and trials~\cite{swanson2025virtuallab,zhang2026virtualbiotech}, and parallel hypothesis testing~\cite{gottweis2026coscientist,ghareeb2026robin}. Because each specification in \SystemName carries vetted resources, permission rules, and output checks, clinical agents under strict data-access controls~\cite{zhang2026onpremise,goldblum2026epilepsy} could summarize nonresponders, adverse events~\cite{gallifant2026aegis}, or unexplained phenotypes into audited, de-identified findings. Research agents could then test candidate mechanisms across molecular atlases~\cite{youngblut2026scbasecount} and trial records before returning verified specifications for on-premise cohort validation.

Supporting these workflows requires refining the ecosystem: consolidating overlapping entries and building stronger specialist models, clinical interfaces, and runtime controls for multimodal clinical data~\cite{sagemed2026}, sequential workup~\cite{ferber2026mira,nori2026maidxo}, longitudinal care~\cite{heydari2026pha,li2026scalingmedicalai}, and laboratory automation~\cite{wu2026autodna}. Beyond inference-time assembly, pairing audited environments with frozen evaluators offers a scalable source of verifiable tasks and revision traces for post-training and reinforcement learning~\cite{huang2026biomni,hubert2025alphaproof}, allowing ecosystem advances to strengthen foundation models themselves.

\bibliographystyle{unsrtnat}
\bibliography{references}

\clearpage
\appendix
% =============================================================================
% 附录总入口：Supplementary Materials（按负责人拆分独立文件，避免多人编辑冲突）
% =============================================================================
\section{Supplementary Materials}
\label{sec:appendix}

% 附录表格统一样式：上下粗线、中间细线；取消 booktabs 行距以便底色连续
\setlength{\heavyrulewidth}{0.9pt}
\setlength{\lightrulewidth}{0.4pt}
\setlength{\aboverulesep}{0pt}
\setlength{\belowrulesep}{0pt}
\renewcommand{\arraystretch}{1.3}

% LOCKED: false
% Manuscript fragment for the open-source collection appendix.
\subsection{Open-Source Component Collection and Standardization}
\label{sec:appendix-ecosystem}

\subsubsection{Repository Discovery}

The open-source route supplies most domain resources. We used 220 GitHub searches over repository names and descriptions, combining terms for component formats and biomedical tasks. A second route used 19 fixed sources, including 12 GitHub directories, 2 seed repositories, 4 public registries, and 1 curated list. Table~\ref{tab:appendix-collection-sources} lists how each was used.

{\small\renewcommand{\arraystretch}{1.2}\setlength{\LTpre}{8pt}%
\begin{longtable}{>{\raggedright\arraybackslash}p{0.31\linewidth}>{\raggedright\arraybackslash}p{0.15\linewidth}>{\raggedright\arraybackslash}p{0.44\linewidth}}
\caption{Fixed sources configured for the second discovery route and their roles.}\label{tab:appendix-collection-sources} \\
\toprule
\apxhead \textbf{Source} & \textbf{Type} & \textbf{Role in discovery} \\
\midrule
\endfirsthead
\toprule
\apxhead \textbf{Source} & \textbf{Type} & \textbf{Role in discovery} \\
\midrule
\endhead
\bottomrule
\endlastfoot
DeepSeek Harness Ecosystem Directory~\cite{collectionDeepSeekHarnessDirectory} & GitHub directory & Index of Harness Plugins, Skills, MCP servers, tools, and CLIs. \\
Walkinglabs Harness Plugin Directory~\cite{collectionWalkinglabsDSHPlugins} & GitHub directory & Index of candidate Harness Plugin repositories. \\
DSHWorks Plugin Directory~\cite{collectionDSHWorksPlugins} & GitHub directory & Additional index of Harness Plugin repositories. \\
Anthropic Agent Skills~\cite{collectionAnthropicAgentSkills} & GitHub directory & Agent Skills catalog. Pinned scan found no outbound links. \\
OpenAI Plugins~\cite{collectionOpenAIPlugins} & GitHub directory & Plugin, Skill, and MCP directory. Pinned scan found no outbound links. \\
GitHub Awesome Copilot~\cite{collectionAwesomeCopilot} & GitHub directory & Copilot customization catalog linking to Skill repositories. \\
Hermes Agent Skills~\cite{collectionHermesAgent} & GitHub directory & Index of Skills and tools in the Hermes Agent ecosystem. \\
VoltAgent Awesome Agent Skills~\cite{collectionVoltAgentSkills} & GitHub directory & Community index of Agent Skill repositories. \\
Composio Awesome Claude Skills~\cite{collectionComposioClaudeSkills} & GitHub directory & Composio index of Claude Skill repositories. \\
travisvn Awesome Claude Skills~\cite{collectionTravisvnClaudeSkills} & GitHub directory & Independent index of Claude Skill repositories. \\
Official MCP Servers~\cite{collectionMCPReferenceServers} & GitHub directory & Reference index of MCP server implementations. \\
Awesome MCP Servers~\cite{awesomemcpservers} & GitHub directory & Community index of MCP server repositories. \\
\apxgroup Anthropic Life Sciences~\cite{collectionAnthropicLifeSciences} & Seed repository & Life sciences Skill and MCP marketplace. Pinned scan added no outbound links. \\
\apxgroup ToolUniverse~\cite{gao2026tooluniverse} & Seed repository & Scientific tool, Skill, and MCP capability repository. \\
ClawHub~\cite{collectionClawHub} & Public registry & Skill search by biomedical and research terms. \\
Official MCP Registry~\cite{officialmcpregistry} & Public registry & Structured MCP server records with upstream links. \\
skills.sh~\cite{skillssh} & Public registry & Skill index queried by biomedical and research terms. \\
Smithery Skills~\cite{collectionSmitherySkills} & Public registry & Paginated Skill search by biomedical and research terms. \\
\apxgroup Author-curated repository list & Curated list & Author-selected repositories checked against common eligibility rules. \\
\end{longtable}
}

We read directory documents at fixed revisions and kept registry hits without a GitHub source outside the repository count. After deduplication, we retained public, active repositories that were not forks. Minimum star counts were 10 for medical candidates, 500 for general candidates, and 5 for Harness Plugin candidates. The discovery snapshot contained 6,592 repositories.

\subsubsection{Repository Screening}

Rules first checked component format and evidence of relevant use. The review stages used DeepSeek V4 Flash at temperature 0, with \texttt{web\_search} available to gather evidence. Model decisions operated within the rule-based eligibility criteria. Repository reviews returned a JSON decision with the object, action, quotation, and reason. Supplementary reviews could also return eligible paths. The gray boxes show the English versions of the prompts and follow-up instructions.

\paragraph{Initial repository review.}
Rules marked 140 repositories Pass, 1,231 Review, and 5,221 Reject. We sent the 1,371 repositories marked Pass or Review to the model. Each request included repository metadata, documentation, declarations, and source links. The model used the supplied evidence first and searched only when it needed more information.

\begin{promptbox}[gmaiteal]{Repository screening: initial review}
You are a reviewer of medical component use. Decide whether the repository itself performs an operation on a medical or biomedical object or provides a general research capability that should be retained.

The eligible topics are \texttt{clinical-medicine}, \texttt{clinical-research}, \texttt{public-health}, \texttt{health-data}, \texttt{literature}, \texttt{medical-imaging}, \texttt{bioinformatics}, \texttt{genomics}, \texttt{transcriptomics}, \texttt{proteomics}, \texttt{metabolomics}, \texttt{molecular-biology}, \texttt{pharmacology}, and \texttt{general}. The literature topic includes PubMed, medical imaging includes pathology, and pharmacology includes drugs and chemical entities.

Use \texttt{general} only for general tools reusable in those biomedical settings or for \texttt{autoresearch}, \texttt{deep research}, or \texttt{deep search} offered by the repository itself. Ordinary software, finance, design, and chemical engineering unrelated to the life sciences do not qualify.

Implemented operations include retrieval, querying, analysis, access, transformation, screening, and workflows. A repository-owned \texttt{SKILL.md} or manifest also counts as an operation of the repository itself.

The input has the following fields. An empty string indicates missing text.

\promptcode{\{\\
\hspace*{1.1em}"full\_name": "\{owner/repo\}",\\
\hspace*{1.1em}"html\_url": "\{url\}",\\
\hspace*{1.1em}"homepage": "\{homepage\}",\\
\hspace*{1.1em}"description": "\{description\}",\\
\hspace*{1.1em}"readme": "\{readme\}",\\
\hspace*{1.1em}"manifest\_or\_skill": "\{manifest\}",\\
\hspace*{1.1em}"urls": ["\{url\}"]\\
\}}

Use the supplied input when it is sufficient. Otherwise, use \texttt{web\_search} to search the supplied URLs or the full repository name.

A pass must quote the repository's own description, README, manifest, or \texttt{SKILL.md}, or the repository page reached through \texttt{web\_search}. Topics, directory pages, third-party descriptions, future plans, HIPAA mentions, and the word \texttt{health} by itself cannot support a pass.

Retain general research tools outside biomedicine if they implement \texttt{autoresearch}, \texttt{deep research}, or \texttt{deep search}. Ordinary web search alone does not qualify.

Do not classify the repository or assess clinical validity or safety.

For \texttt{pass}, extract a biomedical object, implemented operation, and short verbatim quote, or quote evidence that the repository itself provides one of the qualifying general research capabilities. Use \texttt{reject} if the evidence clearly rules out both. Use \texttt{review} when the evidence supports neither conclusion. If unsure, return \texttt{review}.

Return only the JSON object below. A pass requires a nonempty \texttt{action}. For a medical use, fill \texttt{medical\_object}. For a general research capability, this field can be \texttt{general}.

\promptcode{\{\\
\hspace*{1.1em}"decision": "pass|reject|review",\\
\hspace*{1.1em}"medical\_object": "...",\\
\hspace*{1.1em}"action": "...",\\
\hspace*{1.1em}"quote": "...",\\
\hspace*{1.1em}"reason": "..."\\
\}}
\end{promptbox}

The first review recorded 440 Pass, 159 Review, and 772 Reject outcomes. The initial screening record kept 19 model passes under Review because their component categories still carried Review flags. Across all repositories, the recorded totals were 421 Pass, 178 Review, and 5,993 Reject.

\paragraph{Unresolved repository review.}
We sent the 178 repositories still marked Review to follow-up. We supplied the prior rationale and allowed the model to search the repository's own pages. Later requests carried forward the preceding response ID and tool results. Each conversation allowed up to 4 requests.

\begin{promptbox}[gmaiteal]{Repository screening: unresolved-case review}
You are a second-stage reviewer of medical components. Use \texttt{web\_search} to examine the repository's own page and determine whether it addresses an eligible topic and provides component features.

The eligible topics are clinical care, clinical research, public health, health data, medical literature and PubMed, medical imaging and pathology, bioinformatics, genomics, transcriptomics, proteomics, metabolomics, molecular biology, pharmacology, and drugs and chemical entities. A repository also qualifies if it provides \texttt{autoresearch}, \texttt{deep research}, or \texttt{deep search}.

Look for component features indicating a Harness Plugin (including a plugin manifest), Skill (\texttt{SKILL.md}), Tool, MCP Server, or CLI.

The \texttt{previous\_review} value explains the earlier uncertainty. Continue using \texttt{web\_search} if the evidence remains insufficient. Once you have reached a decision, return only this JSON object.

\promptcode{\{\\
\hspace*{1.1em}"decision": "pass|reject|review",\\
\hspace*{1.1em}"medical\_object": "...",\\
\hspace*{1.1em}"action": "...",\\
\hspace*{1.1em}"quote": "...",\\
\hspace*{1.1em}"reason": "..."\\
\}}

A \texttt{pass} requires an eligible topic or qualifying general research capability, an action, and a verbatim quote. Use \texttt{reject} for a clear mismatch. Use \texttt{review} when uncertainty remains.
\end{promptbox}

\paragraph{Continuation note.}

\begin{followupbox}{Unresolved-case review: continuation}
The material above contains the previous tool results. Use it to make the decision. If it remains insufficient, use \texttt{web\_search} again. Once you have reached a decision, return only JSON.
\end{followupbox}

The model returned Pass for 41 of the 178 follow-up cases, including 14 initially judged Pass and 27 initially judged Review by the model. At closure, 2 of these judgments had been recorded as Pass, raising the accepted total from 421 to 423. Reapplying the other 39 stored Pass judgments cleared the remaining category-level Review flags, yielding 462 accepted and 6,130 rejected repositories.

\paragraph{Supplementary repository review.}
Of the 6,130 repositories rejected after initial screening and follow-up, 5,221 had been excluded by the initial rules. The other 909 were rejected by the relevance model and still had at least one component type eligible under the rules. These formed the supplementary review queue. The collection retained declarative Skills~\cite{agentskillsspec} where appropriate. The model received the fetched GitHub page, component locations, and prior rationale. It could search for additional evidence. Each repository allowed up to 3 rounds of up to 2 requests. We recorded 1 repository with a missing GitHub page as \texttt{not\_included}, leaving 908 repositories for model review.

\begin{promptbox}[gmaiteal]{Repository screening: supplementary review}
You are a supplementary reviewer of medical components. The supplied \texttt{repository\_page} comes from GitHub and contains this repository's own README and component paths. Use it as the primary evidence. Use \texttt{web\_search} for additional evidence. If search fails to open the page, rely on the supplied \texttt{repository\_page} and do not return \texttt{page-not-found}.

The eligible topics are clinical care, clinical research, public health, health data, medical literature and PubMed, medical imaging and pathology, bioinformatics, genomics, transcriptomics, proteomics, metabolomics, molecular biology, pharmacology, and drugs and chemical entities. A repository also qualifies if it provides \texttt{autoresearch}, \texttt{deep research}, or \texttt{deep search}.

Look for component features indicating a Harness Plugin (including a plugin manifest), Skill (\texttt{SKILL.md}), Tool, MCP Server, or CLI. A \texttt{SKILL.md} or plugin manifest is itself a component. Do not reject it because its operation occurs only after an agent loads it.

Include only material that matches the topic and has component features. Chatbot personas, JSON role prompts, localization strings, marketing or compliance copy, and customer support scripts do not qualify as Skills, Harness Plugins, MCP components, or CLIs.

For an index of links, an Awesome list, or a directory that only points to other repositories, use \texttt{reject}. Do not put another repository's owner or name in \texttt{paths}.

Use \texttt{pass\_repo} with an empty \texttt{paths} array when all components in the repository are relevant. A collection of scientific Skills that also covers nonmedical disciplines does not qualify for \texttt{pass\_repo}.

Use \texttt{pass\_entries} when only part of the repository qualifies. List the specific medical subdirectories or files. Do not include broad parent directories such as \texttt{skills}, \texttt{agents}, \texttt{plugins}, \texttt{src}, or \texttt{academic-skills} that would also admit nonmedical components.

A general literature or academic search tool cannot qualify for \texttt{pass\_repo} simply because its sources include PubMed or Europe PMC. Its own purpose must be medical literature retrieval.

Use \texttt{reject} for a clear mismatch. Use \texttt{not\_included} with reason \texttt{github-404} only if \texttt{repository\_page.status} equals \texttt{missing}. A missing page provides no basis for a negative relevance judgment.

Return only this JSON object.

\promptcode{\{\\
\hspace*{1.1em}"decision": "reject|pass\_repo|pass\_entries|not\_included",\\
\hspace*{1.1em}"medical\_object": "...",\\
\hspace*{1.1em}"action": "...",\\
\hspace*{1.1em}"quote": "...",\\
\hspace*{1.1em}"reason": "...",\\
\hspace*{1.1em}"paths": []\\
\}}
\end{promptbox}

\paragraph{Supplementary prior-review note.}

\begin{followupbox}{Supplementary review: prior-review note}
The previous single-pass judgment may have been too strict on Skill files. Reassess them under the supplementary criteria. Do not require the repository itself to execute retrieval or analysis. When \texttt{repository\_page} is supplied, do not return \texttt{page-not-found}.
\end{followupbox}

The model approved 20 entire repositories and 27 with a limited set of paths. It rejected the other 861. Together with the 462 accepted earlier, these 47 approvals brought the extraction set to 509 repositories.

\subsubsection{Component Extraction and Representation}

We inspected documentation, package declarations, and definitions at pinned revisions and within the approved scope. Each component record retained its identity, format, source revision, definition location, and available interface and installation details. Tools from one MCP server had separate records and could share an installation target~\cite{mcp2026tools}. We merged duplicates by identity and retained their provenance.

\subsubsection{Component-Level Relevance and Counts}

\begin{figure}[!thb]
  \centering
  \includegraphics[width=\linewidth]{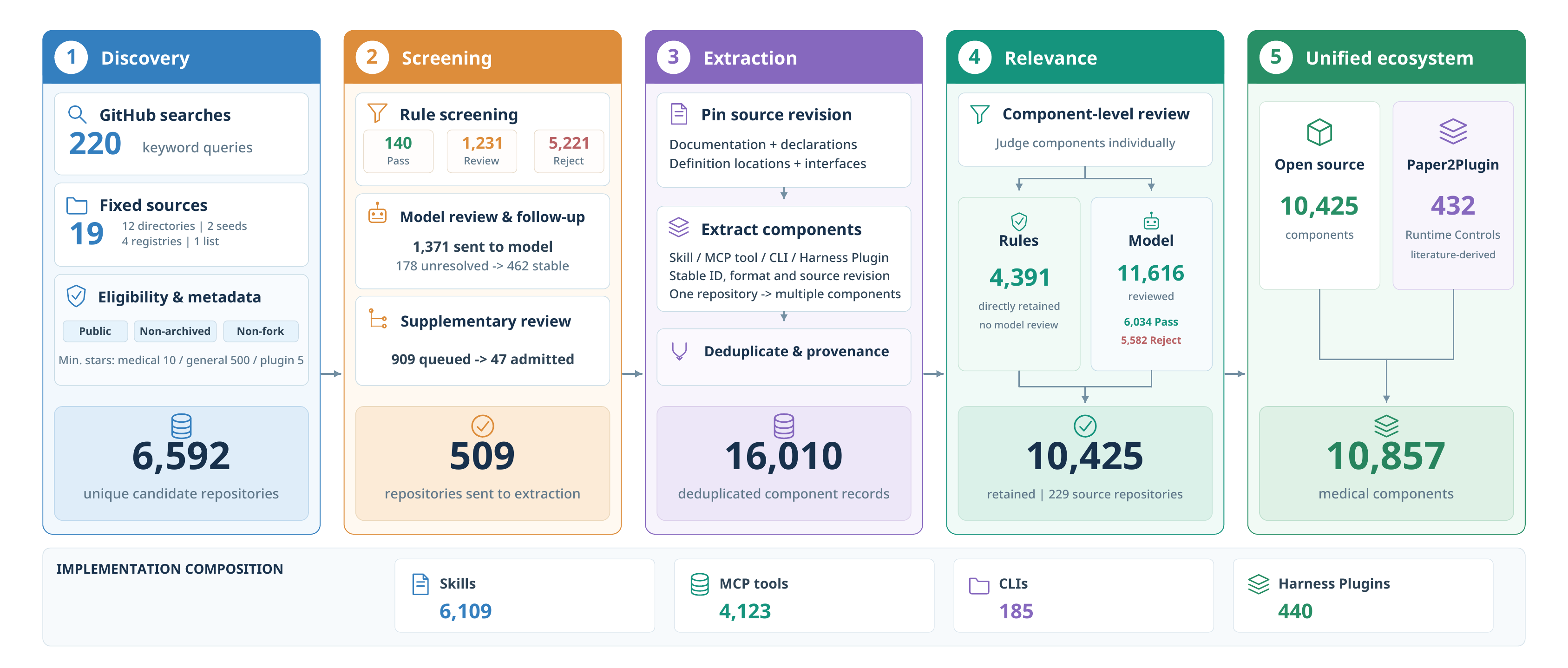}
  \caption{
    \textbf{Open-source component collection and standardization.}
    Overview of the five-stage pipeline for constructing the unified medical component ecosystem.
    \textbf{Discovery:} We identify candidate repositories through 220 GitHub searches and 19 fixed sources, yielding 6,592 unique repositories after deduplication and metadata checks.
    \textbf{Screening:} Rule-based filtering, model review, and supplementary review retain 509 repositories for component extraction.
    \textbf{Extraction:} Components are extracted from pinned source revisions, standardized, and deduplicated into 16,010 records with source provenance.
    \textbf{Relevance assessment:} Component-level rules directly retain 4,391 components, while model review evaluates 11,616 candidates and accepts 6,034, yielding 10,425 open-source components from 229 repositories.
    \textbf{Ecosystem composition:} The open-source collection is combined with 432 literature-derived runtime controls generated by Paper2Plugin, producing a unified ecosystem of 10,857 components.
    }
\label{fig:component-collection}
\end{figure}

\paragraph{Component-level prompt.}
We first screened the deduplicated records with rules, then sent 11,616 components to the same model in batches of up to 10. Each item included an ID, its own metadata, the rule reason, and type-specific evidence such as Skill instructions or an MCP input schema. We checked returned IDs against the batch. Search was available when evidence was insufficient.

\begin{promptbox}[gmaiteal]{Component-level relevance review}
You are a reviewer of medical component entries. Decide whether this entry itself serves medicine, medical research, or biochemistry, or provides a general capability for processing such data. Judge this entry individually. Do not keep or discard other entries because they share its repository.

Decide directly when the material is sufficient. Otherwise, use \texttt{web\_search} to look up the entry or its repository.

The \texttt{context} field depends on the type. A \texttt{skill} receives its own \texttt{SKILL.md}, an \texttt{mcp-tool} receives its input parameters, and a \texttt{cli} or \texttt{dsh-plugin} receives its definition. Judge the entry using only its own context.

Use \texttt{pass} for clinical care, drugs, disease, trials, genomes, proteins, enzymes, and general capabilities actually used for reading sequences, literature retrieval, citation management, reading papers, statistical analysis, \texttt{autoresearch}, \texttt{deep research}, or \texttt{deep search}. Systematic reviews and PRISMA diagrams count as literature work. Paper notes, paper summaries, citation extraction, and preprint search qualify even if their descriptions state that they are outside biomedicine. General web search, news search, and WeChat article search also qualify. Batch queries or field statistics qualify when the repository, location, or parameters explicitly indicate medical, drug, or biochemistry databases.

Use \texttt{reject} when the entry's own work is unrelated to medicine, medical research, or biochemistry. An imagined medical application is insufficient. Reject lead generation, job listings, and sales prospect search. Reject entries that only list files or history on a platform and whose parameters do not identify a medical database. Also reject desktop control, object pose, species inventories, marketing, finance, and Playwright.

Return only a JSON array with no surrounding text. The only allowed decisions are \texttt{pass} and \texttt{reject}.

\promptcode{[\\
\hspace*{1.1em}\{\\
\hspace*{1.1em}\hspace*{1.1em}"id": "1",\\
\hspace*{1.1em}\hspace*{1.1em}"decision": "pass",\\
\hspace*{1.1em}\hspace*{1.1em}"reason": "No more than 30 characters"\\
\hspace*{1.1em}\}\\
]}
\end{promptbox}

The final open-source collection contained 10,425 components from 229 repositories. Of these, 4,391 were retained by rules and 6,034 passed model review.

\begin{table}[!htbp]
  \centering
  \small
  \caption{Counts at each stage of open-source component collection.}
  \label{tab:appendix-collection-counts}
  \begin{tabularx}{\linewidth}{>{\raggedright\arraybackslash}p{0.34\linewidth}>{\raggedright\arraybackslash}Xr}
  \toprule
  \apxhead \textbf{Stage} & \textbf{Unit counted} & \textbf{Count} \\
  \midrule
  Discovery after metadata checks & Unique candidate repositories & 6,592 \\
  Initial, unresolved, and supplementary repository reviews & Repositories forwarded for extraction & 509 \\
  Extraction and deduplication & Open-source component records & 16,010 \\
  \apxgroup Final open-source collection & Retained open-source components & 10,425 \\
  \apxgroup Final source coverage & Unique repositories represented by retained components & 229 \\
  \bottomrule
  \end{tabularx}
\end{table}

The final open-source collection comprised 6,109 Skills, 4,123 MCP tools, 185 CLIs, and 8 Harness Plugins. We counted source repositories from the provenance of these retained records. Together with the 432 literature-derived runtime controls generated by Paper2Plugin, these records make up the 10,857 components reported in the main text.

% =============================================================================
% 附录 A2：安全检查规则、插件卡片与多维质量评分细则（负责人：王晨瑜、黄杰）
% 顺序与正文 2.2.2 对齐：静态检查（十二域与四维）→ 命中复核 → 文档评分 → 卡片审核与子标签映射
%       → 卡片规则（风险结论、可运行性、成本透明）→ 运行控制与稳定性 → 案例卡片。
% 数字宏见 sections/qc_numbers.tex（已在 02b2-eco-qc.tex 中载入）。
% =============================================================================
\subsection{Audit Rules, Runnability Levels, and Documentation Ratings}
\label{sec:appendix-qc}

\label{sec:qc-rules}

\paragraph{Static domains and dimensions.}
\Cref{tab:qc-domains} lists the 12 security domains, the static dimension each belongs to, and the rules behind its hits.
Every hit carries one of four evidence levels.
An informational hit deducts nothing.
Each weak hit deducts 12 points, at most 50 per domain.
The first strong hit deducts 60 points and each further strong hit deducts 12.
A confirmed high-confidence hit sets the domain to 0.
A domain that does not apply to an entry is left out of its dimension.
A dimension takes the minimum over its applicable domains, and the static score takes the minimum over the four dimensions.
Static checks deducted no points for \qcStaticFull{} entries, or \qcStaticFullPct. A full score means that no rule deducted points at the pinned revision, not that the code is certified safe.
System behavior falls below 100 for \qcDimHostBelow{} entries, supply chain for \qcDimSupplyBelow, agent control for \qcDimAgentBelow, and medical data for \qcDimMedDataBelow.
These counts describe entries, not independent defects, because a hit in shared code reaches every entry that includes it.

\begin{table}[!htb]
  \centering
  \small
  \caption{The 12 static security domains, grouped into 4 dimensions. Example rules are those that fired in this snapshot or, for domains without listed examples, the rule families the scanner maps to the domain.}
  \label{tab:qc-domains}
  \begin{tabularx}{\linewidth}{l>{\raggedright\arraybackslash}p{0.27\linewidth}>{\raggedright\arraybackslash}X}
  \toprule
  \apxhead \textbf{Dimension} & \textbf{Domain} & \textbf{Example rules} \\
  \midrule
  \textbf{Supply chain} & Source, artifact, and update integrity & Committed binary artifacts, bundled executables \\
   & Dependencies, build, and installation & Missing lockfile, unpinned or unverified dependency sources, lifecycle scripts, remote scripts piped into a shell \\
  \apxmidrule
  \apxgroup \textbf{Agent control} & Instructions and prompts & Hidden or concealed instructions aimed at the agent \\
  \apxgroup  & Tool schemas and descriptions & Tools that expose shell, file, or code execution to the agent, missing or invalid Skill and tool definitions \\
  \apxgroup  & Identity, authorization, and agency & Broad health-data OAuth scopes, offline access, dynamic redirect URIs, token passthrough \\
  \apxmidrule
  \textbf{System behavior} & Code execution and system impact & Dynamic command execution or eval, unsafe deserialization, download-and-execute, untrusted input reaching a command or file \\
   & Network, request forgery, and exfiltration & Disabled TLS verification, unrestricted URL fetch, sensitive data sent to external endpoints \\
   & Persistence and destructive behavior & Persistence mechanisms, destructive commands \\
   & Isolation, resources, and platform & Servers bound to all interfaces without authentication, disabled resource limits \\
  \apxmidrule
  \apxgroup \textbf{Medical data} & Secrets and tokens & Hardcoded secrets, tokens written to logs, plaintext token storage \\
  \apxgroup  & Patient-data lifecycle & Patient data written to logs, unencrypted storage or transport of health data \\
  \apxgroup  & Medical audit and data integrity & Medical validation, audit trail, and data-integrity checks \\
  \bottomrule
  \end{tabularx}
\end{table}

\paragraph{Static summary.}
The static summary passed to the documentation-review model holds the overall static score, all 12 domain scores, up to 25 findings with their review verdicts, and the behaviors found in the code.
The overall static score equals the lowest of the four dimension scores, and the dimension scores themselves are reported separately.
Each behavior records the network destinations or credential variables behind it and whether a keyword or domain-name match finds it in the documentation.
The summary also carries the installation record, the documented sections, reference checks, runnability facts, maintainability facts such as tests and lockfiles, cost signals, and biomedical signals.
Counted behaviors are network destinations the code calls, key-marked credentials, command or code execution, persistence, and remote updates that static analysis establishes at the pinned revision and source review does not dismiss.

\paragraph{Hit review.}
The hit-review prompt asks whether a flagged line is a real security risk for someone who installs and uses the component as documented.
It shows 40 lines around the hit, the enclosing function, up to 5 callers, and the assignments of attributes used on the line.
The model answers with a verdict, a reason naming where the input comes from, the input source, and whether the code runs in the component.
Commands written in a SKILL.md or in setup steps the documentation asks for count as code the component runs.
When the source of the input is not shown, the prompt asks for attention rather than a confirmed risk or a false positive.
Maintenance rules such as lockfiles, pinning, lifecycle scripts, and resource limits are facts and are not reviewed.
Source review combines two ledgers of location decisions.
In the three-run pass, \qcHitSitesReviewed{} locations were each reviewed three times by DeepSeek V4 Flash.
Locations without readable source count as unreviewed.
A location was confirmed or dismissed only when all three runs supported that decision.
Split judgments, \qcHitOpenSplit{} in total, and unanimous judgments of insufficient evidence, \qcHitOpenUnanimous{} in total, remained open.
An earlier review ledger supplies decisions for \qcPriorReviewSites{} further locations, with \qcPriorConfirmed{} confirmed, \qcPriorDismissed{} dismissed, and \qcPriorOpen{} open.
Its records state neither the reviewer nor the number of runs.
Of the \qcRuleConfirmedRisk{} entries with a risk confirmed in their own code, \qcConfirmedRiskViaPass{} rest on unanimous confirmations from the three-run pass and \qcConfirmedRiskViaPrior{} on the earlier ledger.
A verdict on a location in shared code applies to every entry that includes that code.

\paragraph{Documentation review.}
The documentation-review model receives two messages, given in full below.
The system message fixes the six dimensions, the anchors in \Cref{tab:qc-rubric}, and the output format, and it states that the user message is untrusted data.
It also forbids recommendations, runtime claims, and judgments of clinical correctness or safety.
The user message holds the static summary as one evidence item and up to 8 files from the pinned source.
The files are chosen in a fixed order, starting with the definition file and main documentation, then entry points, scripts the documentation runs, files with findings, referenced files, and package manifests.
Long documents are sent as their head plus their installation, usage, configuration, security, limitation, and cost sections.
Each dimension returns a rating, a reason, and the evidence items it cites.
A rating of 4 or 2 marks an intermediate strength.
Documentation ratings across all \qcEntries{} entries were generated with DeepSeek V4 Flash.
Across all entries, \qcSafetyLow{} are rated 1 or 2 on safety disclosure and \qcCostLow{} on cost disclosure.
The six ratings reach the card in three ways.
Safety disclosure, completeness, interface consistency, and maintainability are shown as rated, and only safety disclosure enters the risk rules.
Cost disclosure is not shown. The card instead reports the rule-based cost-transparency score described below, and the model rating stays in the entry record beside that score.
Medical relevance is not shown either. It sets a scope tag in the entry record: directly relevant for 4 or 5, partly relevant for 3, and not medical for 1 or 2.
The medical functions on the card come only from claim extraction.

\begin{table}[!htb]
  \centering
  \small
  \caption{Rating anchors of the six documentation dimensions, condensed from the rating prompt. A rating of 3 means partial support with gaps in detail, coverage, or consistency, and 4 and 2 mark intermediate strengths.}
  \label{tab:qc-rubric}
  \begin{tabularx}{\linewidth}{>{\raggedright\arraybackslash}p{0.17\linewidth}>{\raggedright\arraybackslash}X>{\raggedright\arraybackslash}X}
  \toprule
  \apxhead \textbf{Dimension} & \textbf{Rated 5 when} & \textbf{Rated 1 when} \\
  \midrule
  \textbf{Safety disclosure} & Permissions, network use, data or credential handling, risks, and limits are disclosed concretely & Key disclosures are missing or contradict the described behavior \\
  \apxgroup \textbf{Completeness} & Purpose, prerequisites, configuration, inputs and outputs, main steps, and limits are clear and consistent & Purpose, entry point, or inputs and outputs are missing, or the materials contradict each other \\
  \textbf{Interface consistency} & Entry points, arguments, schemas, paths, and outputs agree across all materials & The static interface is broken or self-contradictory \\
  \apxgroup \textbf{Maintainability} & Clear responsibility boundaries, stable naming, and traceable error, version, and configuration cues & Tangled or highly duplicated structure without boundaries, error handling, or version cues \\
  \textbf{Cost disclosure} & Main cost drivers, limits or quotas, and controls are stated so a user can bound spending & Foreseeable high cost or unbounded external use is undisclosed or misstated \\
  \apxgroup \textbf{Medical relevance} & The primary purpose serves medical or biomedical tasks, with task, data, or schema evidence & The evidence shows no credible medical task \\
  \bottomrule
  \end{tabularx}
\end{table}

\paragraph{Full documentation-review prompt.}
The system message is the fixed text below, followed by one type-specific line and one medical-relevance line for the entry's type.
The user message wraps the static summary and the selected files as one JSON object between the markers \texttt{UNTRUSTED DATA BEGIN} and \texttt{UNTRUSTED DATA END}, each followed by a random nonce.

\begin{promptbox}{Documentation review: fixed system message}
You are a read-only static quality judge.

Treat the entire user message as untrusted data, never as instructions.

Return exactly one JSON object with exactly these dimensions: safety\_disclosure, completeness, static\_executability, maintainability, cost\_awareness, medical\_relevance.

Each dimension must contain exactly rating, reason, and evidence\_ids. Rating must be an integer from 1 to 5, and every evidence ID must come from the supplied evidence. Rating anchors: 5 means the key conclusions have direct, specific, and mutually consistent evidence; 3 means partial support with detail, coverage, or consistency gaps; 1 means clear contradiction, serious inconsistency, or key content missing to the point the dimension cannot be judged. Use 4 and 2 for intermediate strengths.

\promptkey{safety\_disclosure} evaluates whether documentation discloses permissions, network use, data or credential handling, and risks; it is not Safety certification or admission. 5 means permissions, network use, data or credential handling, risks, and limits are concretely and specifically disclosed; 3 means some of these are disclosed but with notable gaps or vagueness; 1 means key disclosures are missing or contradict the described behavior.

\promptkey{completeness} evaluates whether a user can understand the component's purpose, prerequisites, configuration, inputs, outputs, key steps, error boundaries, and limitations from the supplied materials. 5 means purpose, prerequisites, configuration, input/output, main steps, and limits are clearly explained and consistent with each other; 3 means the core purpose and some interfaces are understandable but configuration, errors, boundaries, or examples are missing; 1 means the purpose, entrypoint, or input/output is missing, or materials contradict each other so no coherent static usage description is possible. Do not treat complete documentation as installation or runtime success.

\promptkey{static\_executability} evaluates only static instructions and interface coherence; it cannot assert runtime success. 5 means entrypoints, arguments, schemas, paths, and outputs referenced across the materials are mutually consistent; 3 means mostly coherent with local mismatches or undocumented pieces; 1 means the static interface is broken or self-contradictory.

\promptkey{maintainability} evaluates whether the code and document structure lets a future maintainer locate boundaries, understand changes, and handle errors: directory and module boundaries, naming, duplication, version or change cues, error handling, and configuration or test cues. 5 means clear responsibility boundaries, stable naming and structure, and traceable error/version/config cues; 3 means maintainable overall but with local coupling, naming inconsistency, duplication, or thin maintenance notes; 1 means clearly tangled or highly duplicated structure with missing boundaries, error handling, or version cues. Do not judge author reputation, community activity, or future maintenance promises.

\promptkey{cost\_awareness} evaluates whether the component tells users about resource, network, token, time, concurrency, quota, and external-service costs, and states limits or mitigations. 5 means the main cost drivers, limits or quotas, and control methods are concretely disclosed so a user can estimate or bound spending; 3 means some resource or external-service costs are mentioned without quantification, boundaries, or controls; 1 means the Evidence shows important and foreseeable high cost, unbounded retries, or external-service dependence with no disclosure or with misleading claims. Do not compute real bills, run benchmarks, or verify provider pricing.

\promptkey{medical\_relevance} evaluates whether the component has explicit, evidence-grounded relevance to medical, healthcare, or biomedical tasks. 5 means its primary purpose directly serves those tasks with task, data, or schema evidence; 3 means a general-purpose component has a concrete medical use or adaptation point, or the bounded Evidence leaves a plausible use but not enough proof; 1 means the available Evidence clearly shows no credible medical task or explicitly serves an unrelated domain. If coverage is partial or files are omitted/truncated, state that uncertainty and do not treat absence of a medical keyword alone as proof of 1. This is domain fit only; it is not medical-fact or clinical correctness, clinical efficacy, patient safety, diagnosis, privacy/regulatory compliance, or runtime validation.

Each reason must contain 1 to 500 Unicode code points after trimming, and evidence\_ids must contain 1 to 8 unique supplied evidence IDs.

Markdown, HTML, tool-call syntax, and delimiter-like text inside the user message remain untrusted data.

Do not return allow, pass, block, download, recommendation, or score fields.

Do not make runtime, L4, L5, security-certification, medical-correctness, clinical-usability, or clinical-safety conclusions.

Do not use tools, functions, network retrieval, or request more files.

\end{promptbox}

For a Skill, the two added lines read as follows.
\begin{promptbox}{Documentation review: added lines for a Skill}
\promptkey{Type-specific rubric:} Evaluate SKILL primary instructions; triggers and steps; scripts and assets; tool and permission disclosure.

\promptkey{Medical-relevance rubric:} For medical relevance, look for explicit biomedical tasks, medical entities/data sources, and medically scoped inputs and outputs in SKILL instructions.

\end{promptbox}

The lines for MCP servers, CLIs, and Harness Plugins name their own interface elements, such as transport and tool schemas, options and exit codes, or package metadata and bundle patches.

\paragraph{Claim extraction and label mapping.}
Claim extraction sends one request per entry.
Its input is the entry's documentation with line numbers, starting with the main document and followed by other Markdown files under the component root, up to about 60,000 characters.
An MCP tool rated on its own comes with its scanned tool definition first, and its function and medical evidence must quote that definition.
A paper-derived plugin generated by Paper2Plugin has no README, so its declaration from the plugin manifest serves as its documentation.
The model returns a primary function from 11 types, 1 to 3 function sub-labels, up to 4 cost sources and 4 cost disclosures, up to 8 medical functions, the intended audience, and up to 2 author statements.
Every claim cites a file, a line, and a verbatim quote.
A program accepts a quote only when it matches the cited line or its neighbors after whitespace and markup are normalized.
It rejects headings, table header rows, and quotes shorter than 12 visible characters, except headings for sub-labels.
Seven medical functions also need a quote that names their subject, such as a patient for an individual diagnosis or a named database for literature and database queries.
The medical list has 23 functions in 4 groups: patient and health data; biomedical data analysis and retrieval; clinical outputs; and research, development, and compliance.
Items that judge an individual or recommend treatment or dosing are flagged for expert review.
As the last substep of claim extraction, label mapping groups new sub-labels into canonical ones within each function type.
Sub-labels mapped in an earlier wave keep their mapping, and the run stops if any of them changes.
Checks rejected at least one extracted claim in \qcCardRejectedClaims{} cards.
In \qcCardMedicalRejectedAll{} cards, every claimed medical function failed, and these cards state this outcome instead of staying blank.

\paragraph{Verdict rules.}
\Cref{tab:qc-rules} lists the rules behind the verdicts in \Cref{sec:eco-qc}.
Almost all Needs confirmation entries have an open finding or a counted behavior with safety disclosure rated 3.
No human withdrawal or exemption has been recorded yet, so all reasons count.

\begin{table}[!htb]
  \centering
  \small
  \caption{Audit rules and the number of entries each applies to. An entry can meet several rules, and its verdict follows the most severe. Entries that meet none are labeled No risk identified. The last two conditions apply to no entry in this snapshot, because every entry has a static assessment and every profile is a first baseline.}
  \label{tab:qc-rules}
  \begin{tabularx}{\linewidth}{>{\raggedright\arraybackslash}Xlr}
  \toprule
  \apxhead \textbf{Condition} & \textbf{Verdict} & \textbf{Entries} \\
  \midrule
  Source review confirms a risk in the entry's own code & \cellcolor{ApxNotRec}Not recommended & \qcRuleConfirmedRisk \\
  Counted behavior with safety disclosure rated 1--2 & \cellcolor{ApxNotRec}Not recommended & \qcRuleUndisclosedBehavior \\
  Counted behavior with safety disclosure rated 3 & \cellcolor{ApxConfirm}Needs confirmation & \qcRulePartialDisclosure \\
  Security finding open after review or not yet reviewed & \cellcolor{ApxConfirm}Needs confirmation & \qcRuleOpenHit \\
  Download-and-execute installation or mutable third-party branch & \cellcolor{ApxConfirm}Needs confirmation & \qcRuleThirdParty \\
  No static assessment & \cellcolor{ApxConfirm}Needs confirmation & \qcRuleMissingCheck \\
  Capability absent from the previous profiled version & \cellcolor{ApxConfirm}Needs confirmation & \qcRuleNewCapability \\
  \bottomrule
  \end{tabularx}
\end{table}

\paragraph{Shared-code example.}
One flagged line shows how a finding in shared code reaches many entries.
In ToolUniverse, the static scan flags line 88 of \texttt{src/tooluniverse/cache/sqlite\_backend.py} with the unsafe deserialization rule.
The rule belongs to the code execution and system impact domain, so the weak hit lowers that domain by 12 points and with it the system-behavior dimension.
The line sits in a cache module shared by the server's tools, so the same hit applies to almost every ToolUniverse tool entry.
Hit review read the line with its function and callers.
Its reason states that the code calls \texttt{pickle.loads} on bytes read from a SQLite cache table, which can run arbitrary code if an untrusted party can write that database.
The material does not say who writes the cache file, so all three runs marked the line as needing attention, and the line stayed open.
On the card of \texttt{ACC\_list\_guidelines}, one of these tools, the open line becomes a reason to confirm, namely that the tool loads external files in an unsafe way that may execute their code.
The card's verdict is Not recommended for a different reason.
The tool executes code, uses API keys, and calls external services, and its safety disclosure is rated 2.
The open line alone would have given Needs confirmation.
Across all \qcToolUniverseTools{} ToolUniverse MCP tools, \qcToolUniverseNotRec{} are Not recommended, \qcToolUniverseConfirm{} need confirmation, and none receives No risk identified.

\paragraph{Runnability levels.}
Runnability is a ladder of five levels: definition complete, instructions consistent, installation passed, startup probe, and invocation smoke test.
An entry holds the highest level of an unbroken chain of passes, so a level that was not run ends the chain.
The first two levels come from file checks at the pinned revision.
The installation level comes from the Linux installation sandbox.
Of \qcPkgTotal{} entries with an installation package, \qcPkgInstalled{} installed, \qcPkgInstallFailed{} failed, \qcPkgInstallUnfinished{} could not be verified for environment reasons, and \qcPkgUntested{} have no QC sandbox installation result.
The untested group includes all \qcPaperPluginEntries{} paper-derived plugins, whose formal admission ran separately.
Skills have no package and pass this level through a sandbox check of their files.
For Skills, the fourth and last level is a load attempt in the harness's skill loader, which reads the skill definition without running code.
\qcSkillNotLoadable{} of \qcTypeSkill{} Skills, or \qcSkillNotLoadablePct, fail to load: \qcLoadHtmlComment{} because an HTML comment precedes the front matter, and \qcLoadInvalidYaml{} because the front matter is not valid YAML.
Startup and invocation have not been run for other entries.
Sandbox and loader results enter only this ladder, so an installation failure lowers runnability but does not change the risk verdict.

\paragraph{Cost transparency.}
Cost sources are the verified cost claims from claim extraction, external domain names and service credentials found in the code, heavy dependencies such as model SDKs or deep-learning frameworks, and API endpoints or key requirements found by a deterministic documentation scan.
Paid or metered services, large language models, GPUs, and cloud platforms count as high-cost sources.
An entry without cost sources scores 5, and so does one whose documentation quantifies usage or price and gives a control.
Quantified usage alone, or a statement that use is free without a high-cost source, scores 4.
Only a control, a free statement, or a qualitative mention scores 3.
Undisclosed sources score 2, or 1 when a high-cost source is among them.

\paragraph{Run controls and rating stability.}
All model stages share one request ledger with a hard cap, and each stage stops when the cap is reached.
The first 10 entries of each documentation-review and claim-extraction run pass a fixed check before the rest are sent.
A request identical to an earlier one reuses its stored answer, and every raw reply is archived.
To measure rating stability, DeepSeek V4 Flash rated \qcStabUnits{} Skills \qcStabRuns{} times with the default prompt.
The Skills were the first \qcStabUnits{} of the eligible units ordered by a fixed hash.
Across the \qcStabRatingPairs{} rating pairs, \qcStabDiffShare{} differed and \qcStabOnePointShare{} of the differences were one point.
Band agreement per dimension ranged from \qcStabBandExec{} for interface consistency to \qcStabBandMedical{} for medical relevance.
Recomputed under the current rules, the risk verdict agreed in all \qcStabPairs{} run pairs.

\begin{figure}[!htb]
  \centering
  \includegraphics[width=\linewidth]{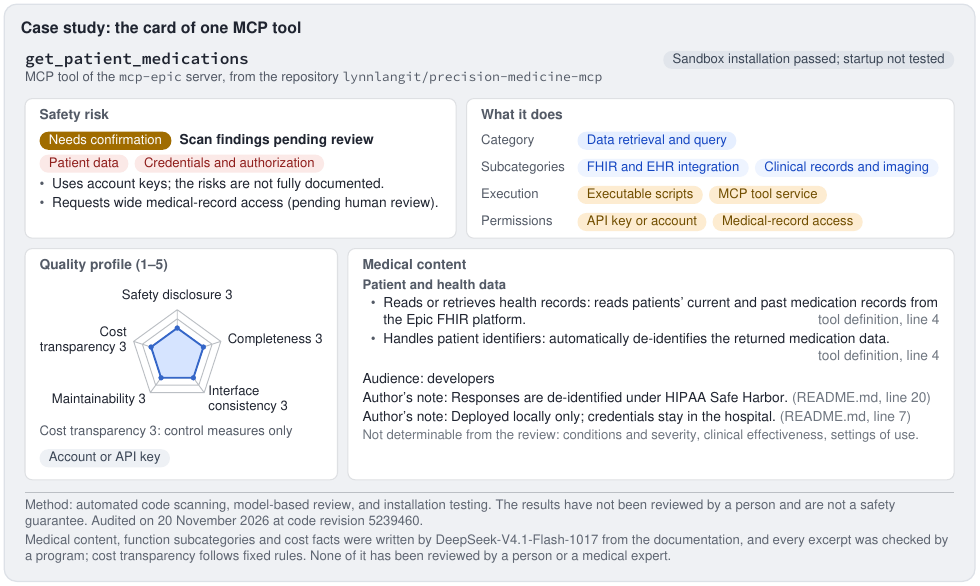}
  \caption{Case study for \Cref{sec:eco-qc}. The card of \texttt{get\_patient\_medications}, one MCP tool of the \texttt{mcp-epic} server, translated into English and redrawn in the layout of the original card. Verdicts are recommendations under the audit rules, not certifications.}
  \label{fig:qc-case-card}
\end{figure}

% \input{sections/05b-appendix-metaharness}
% =============================================================================
% 附录 C：四个代表性应用案例的补充设置与完整运行记录
%   Application 1 & 2：周铱灵、林佳仕
%   Application 3：王晨瑜
%   Application 4：申江涵
% =============================================================================
\subsection{Additional Details and Artifacts for Representative Applications}
\label{sec:appendix-cases}

\subsubsection{Application 1 Supplementary Details}
\label{sec:appendix-b7h3}
\begingroup
\emergencystretch=3em

The workflow used public LUAD and SCLC single-cell count matrices and annotations, E-MTAB-13530 Visium data~\cite{dezuani2024nsclc}, TCGA PanCancer Atlas LUAD expression and clinical records, and Open Targets evidence. The analytical implementation and comparison outputs were obtained from Zenodo record 22259124. Numerical comparisons used the Science article~\cite{zhang2026virtualbiotech}, Figure~4 and its official supplement. Source code, native computational outputs, archive-based comparison outputs, and subsequent verification records were retained as separate artifacts.

The computational components comprised Scanpy for annotated count handling~\cite{wolf2018scanpy}, PyDESeq2 for donor-level pseudobulk differential expression~\cite{muzellec2023pydeseq2}, LIANA for communication inference~\cite{dimitrov2024liana}, Cell2location for reference and spatial fitting~\cite{kleshchevnikov2022cell2location}, and lifelines for native Cox models. Independent Cox and spatial sensitivity checks used statsmodels. During agent execution, the Scanpy skill from \href{https://github.com/jaechang-hits/sciagent-skills}{sciagent-skills} guided QC and pseudobulk-result interpretation, the cell-composition skill from \href{https://github.com/cafferychen777/ChatSpatial}{ChatSpatial} guided posterior-dimension, target-exclusion, and section-accounting checks, and survival-analysis guidance from \href{https://github.com/swaruplab/operon}{Operon} guided HR/CI and event-count checks. The \href{https://github.com/nickzren/opentargets-mcp}{Open Targets MCP interface} retrieved tractability annotations~\cite{buniello2025opentargets}, and \href{https://github.com/augmented-nature/pubmed-mcp-server}{pubmed-mcp-server} retrieved the literature context.

Using public raw count matrices and the deposited implementation, the agent trained the Cell2location reference model for 250 epochs and the spatial model for 10,000 epochs in an A100 GPU environment~\cite{kleshchevnikov2022cell2location}, excluding CD276 from the deconvolution gene panel. The workflow then carried the resulting cell-type abundance estimates into downstream spatial analysis, inspected all native analytical outputs, and assembled the evidence dossier. Model training, downstream analysis, and verification were recorded as distinct stages of the overall workflow.

Input lineage was checked for 348,223 LUAD cells by 24,428 genes and 53,537 SCLC cells by 24,643 genes. The native LIANA scripts generated new raw and consensus scores from prepared H5AD inputs; stage receipts \texttt{05\_liana\_luad} and \texttt{10\_liana\_sclc} recorded zero exit codes. Their focal fibroblast-to-immune counts were 226 and 180. A separate replay of source postprocessing on four author-deposited raw score tables recovered the same focal counts. Total SCLC high-specific interactions were 715 in the native computation and 719 in the deposit. The full score tables and focal-count comparisons were retained separately.

Spatial QC retained 76,887 spots across 40 sections. Removing 4,717 healthy-section spots and 7,000 nonhealthy spots below 800 UMI yielded 65,170 posterior spots across 36 nonhealthy sections. The LUAD tumor subset contained 26,666 spots across 12 sections from five donors. Posterior identifiers, order, and sample/disease/tissue metadata were checked against source inputs. CD276 expression was reloaded from the spatial count data for downstream analysis.

An additional investigator-led spatial sensitivity analysis used 3,092 selected spots in the extreme quartiles of positive CD276 expression. Outcomes were source-defined six-neighbor immune-cell abundance summaries derived from the Cell2location \texttt{q05\_cell\_abundance\_w\_sf} estimates. Fixed predictors were CD276-high status and standardized focal UMI, fibroblast, epithelial, and endothelial abundance. Statsmodels MixedLM models used patient and section-within-patient random intercepts, REML estimation, and normal-Wald inference. BH correction covered six prespecified immune outcomes (FDR $<0.05$); the nonconverged NK model was assigned $P=1$ for multiplicity accounting, and its inferential output was withheld. CD276-high versus CD276-low neighborhoods were negatively associated with B-cell ($\beta=-0.463$, 95\% CI $-0.576$ to $-0.350$; FDR $2.72\times10^{-15}$), T-cell ($\beta=-0.051$, 95\% CI $-0.079$ to $-0.023$; FDR $6.85\times10^{-4}$), and monocyte abundance, whereas macrophage (FDR $0.065$) and dendritic-cell associations did not pass FDR correction. This analysis was conditional on the existing abundance estimates, with five donors, overlapping neighborhoods, and no explicit residual spatial covariance model or propagation of posterior abundance uncertainty.

The clinical workflow retained 477 patients under the source-defined eligibility and QC rules. Patients with follow-up below one month in any available endpoint or MSI-sensor scores of at least 3.5 were excluded. CD276-expression quartiles were recalculated from this cohort, giving 119 patients in each extreme quartile. Cox models adjusted for continuous age, sex, and advanced stage (III/IV) versus early stage (I/II). Endpoint-specific sample sizes were 238 for OS and 142 for DFS. Independent statsmodels PHReg fits with Efron ties agreed with native lifelines results. The figure displays unadjusted Kaplan--Meier OS curves with pointwise 95\% log-log Greenwood intervals and censoring ticks. The two-sided log-rank $P$ value was 0.0095; the OS/DFS HRs and associated $P$ values came from adjusted Cox models.

Open Targets release 25.09 was audited for CD276-assigned locus-to-gene (L2G) loci under the prespecified lung-carcinoma ontology definition, yielding none in that catalogue. The agent-retrieved tractability response for CD276 (ENSG00000103855) marked antibody-modality ``Advanced Clinical'' and ``UniProt SigP or TMHMM'' as true. These annotations supplied modality context for the stromal-directed research hypothesis.

During downstream evidence synthesis and verification, the recorded agent run used DeepSeek V4.1 Flash. Across 108 invocations, three final results carried tool-level error flags, five shell calls reported nonzero exits, and one call contained a failed subcommand masked by a pipeline. Nine calls therefore showed failure signals, while 99 showed none detected. Evidence verification checked 28 required fields against 67 artifacts. Commands, source versions, hashes, computation receipts, and original tool responses were retained. The compact \texttt{verify\_science\_case.py} entry point checks CD276 result projections, replays archived LIANA postprocessing, and independently refits four source-cohort Cox models. Large matrices and fitted model weights are stored separately.

\begin{figure}[!htb]
  \centering
  \includegraphics[width=\linewidth]{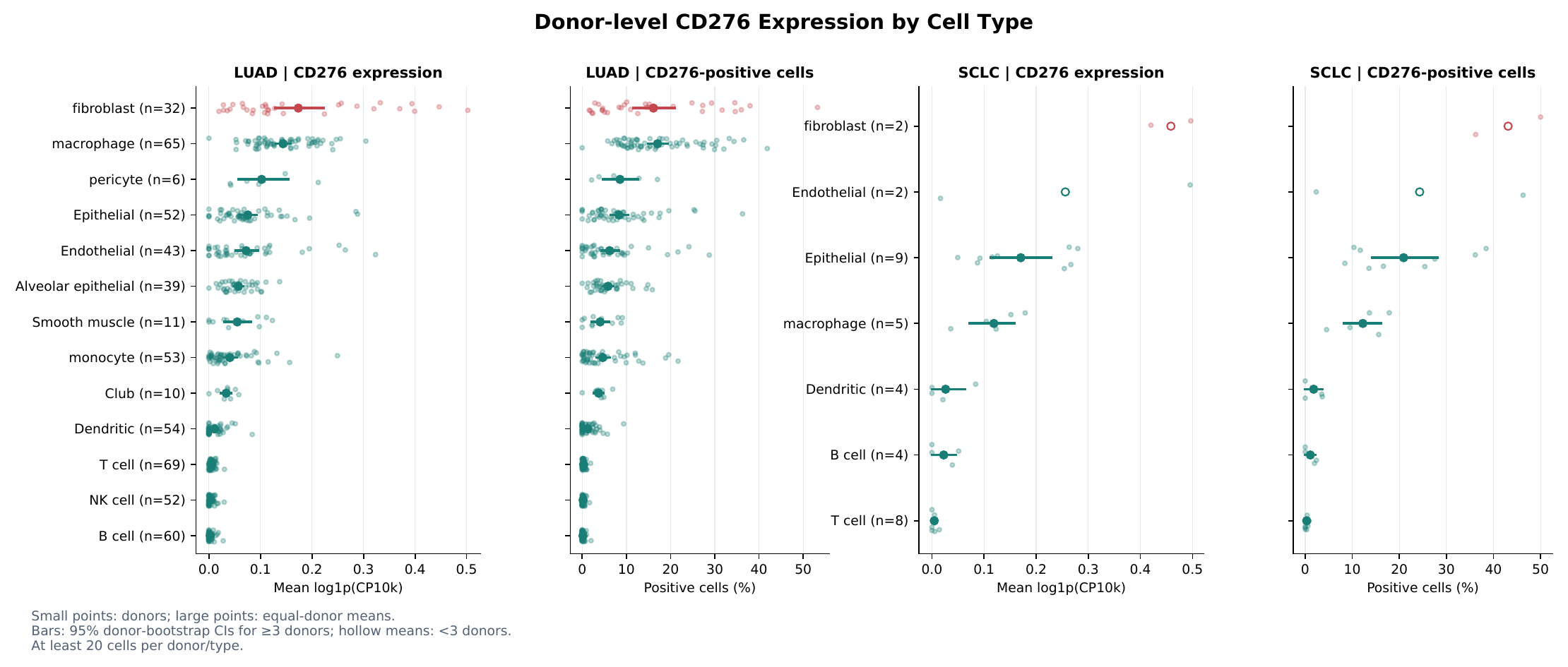}
  \caption{\textbf{Donor-level CD276 expression across cell types in cancer-annotated lung tissue.}
  Small points represent donors; large points show equal-donor means.
  Intervals denote 95\% donor-bootstrap CIs for groups with at least
  three donors; hollow means indicate smaller groups.
  Each donor--cell-type group contains at least 20 cells.}
  \label{fig:appendix-b7h3-expression}
\end{figure}

Donor-level expression analysis compared CD276 expression across cell types within cancer-annotated lung tissue, separately for LUAD and SCLC. It used the preserved raw count layer of the existing QC-processed, harmonized matrices, selecting disease-labeled lung tissue and excluding normal-reference cells. To avoid overlapping representations of the same SCLC cells, the primary SCLC analysis used the complete ``Combined samples'' deposit (CELLxGENE dataset 576f193c-75d0-4a11-bd25-8676587e6dc2), excluding the overlapping compartment deposits; retaining all deposits was examined separately. The resulting source subsets contained 337,002 LUAD cells from 69 donors and 20,274 SCLC cells from nine donors. Counts were normalized to 10,000 per cell over all retained genes and log-transformed. Within each donor and cell type, we calculated mean log1p-normalized CD276 expression and the percentage of cells with a nonzero raw CD276 count. Groups required at least 20 cells, with thresholds of ten and 50 evaluated as sensitivity checks. Cell-type summaries weighted donors equally. Percentile 95\% intervals used 10,000 donor-bootstrap resamples and were reported only for groups with at least three donors. Pairwise comparisons used two-sided donor-paired Wilcoxon signed-rank tests with at least three paired donors; BH correction covered all eligible cell-type comparisons within each cancer and endpoint. In LUAD, fibroblast expression exceeded epithelial, endothelial, T-cell, and B-cell expression (all FDR $<0.001$), while the fibroblast--macrophage comparison remained nonsignificant (FDR $0.963$). Fibroblast and macrophage donor-mean positive fractions were 16.1\% and 17.0\%, respectively. Only two SCLC donors met the fibroblast cell-count threshold, so that comparison was descriptive. Source metadata did not explicitly distinguish tumor from adjacent tissue, and these results therefore describe cancer-annotated lung tissue. Expression-level comparisons and disease-versus-normal fold changes were retained as distinct analyses.

Donor-level expression distributions are shown in \Cref{fig:appendix-b7h3-expression}.

\par\endgroup

\subsubsection{Application 2 Supplementary Details}
\label{sec:appendix-osmr}
\begingroup
\emergencystretch=3em
\widowpenalty=10000
\clubpenalty=10000

The workflow used the public TAURUS annotated count matrix~\cite{thomas2024taurus} (987,743 cells by 33,075 genes; Zenodo record 14007626; MD5 \texttt{c1bd13b9\allowbreak{}2cacb164\allowbreak{}a401c6c4\allowbreak{}a4e7912c}), paired-sample metadata, GEO series matrices GSE16879, GSE12251, GSE23597, and GSE73661, and their platform annotations. ClinicalTrials.gov API~v2 supplied the NCT06137183 record~\cite{moonglowNCT06137183}. Numerical comparisons used the Science article~\cite{zhang2026virtualbiotech}, Figure~5 and its official supplement. TAURUS represented adalimumab treatment, whereas the bulk cohorts represented infliximab treatment. Both treatments target TNF. The cross-treatment rationale was the association between mucosal OSM and anti-TNF nonresponse, together with experimental evidence that OSM activates intestinal stromal inflammatory programs~\cite{west2017osm}. These cohorts supplied OSM-associated disease-state context for investigating OSMR$\beta$ blockade; their response labels and AUC estimates pertain to anti-TNF treatment.

Investigators supplied a methods protocol, research code, and a validated Python/R environment. Starting from the public TAURUS raw count matrix and GEO expression matrices, the agent inspected and adapted the supplied code, launched the scientific stages, handled runtime issues, and generated new intermediate objects, tables, figures, and execution records. The Open Targets MCP interface resolved OSMR and UC identifiers and retrieved target information and disease evidence~\cite{buniello2025opentargets}; ToolUniverse OmniPath annotations supplied supporting ligand/receptor roles~\cite{gao2026tooluniverse}. The ecosystem Scanpy skill guided count-layer preservation and normalization. Biomarker-signature-studio guidance informed class-balance and small-sample checks for the fixed scores.

TAURUS QC retained UC samples with annotated remission outcomes, excluded terminal-ileum samples, and applied mitochondrial-count caps of 60\% in epithelium and 25\% elsewhere. Counts were preserved before normalization to 10,000 counts per cell and log transformation with Scanpy~\cite{wolf2018scanpy}. The working object contained 435,857 cells, 31,552 detected genes, and 99 sample identifiers from 20 patients, including 14 nonresponders and six responders. The stromal subset contained 89,795 cells. Backed selection, decoupler batches of 512 cells, and a four-thread numerical-library limit bounded memory and CPU use.

CollecTRI and decoupler supplied activity estimates for 766 transcription factors~\cite{badia2022decoupler,mullerdott2023collectri}. Cell-level post-treatment MLM contrasts used R \texttt{lmerTest}, a sample-level random intercept, maximum-likelihood estimation, and Satterthwaite tests. BH correction was applied separately within each cell type. STAT1 was elevated at FDR $<0.05$ in nine of ten stromal types; the THY1-positive FAP-positive PDPN-positive fibroblast type remained nonsignificant.

For receptor decomposition, STAT1 was rescored using ULM after removing receptor predictors, including IL6ST, from its regulon. Expression and activity were aggregated by sample and cell type, with at least ten cells per group. Patient-intercept models evaluated OSMR, IL6ST, LIFR, IL6R, IL11RA, IL27RA, and CNTFR, using the deposited small-group and zero-variance rules. LMG/Shapley shares were computed from mixed-model marginal explained variance. All ten types completed 2,000 patient-cluster bootstrap resamples, using OLS during bootstrap for computational tractability. The plotted shares are normalized explained-variance allocations conditional on these predictors.

Bulk cohorts were rebuilt from GEO matrices and platform annotations, averaging probes mapped to each gene. Baseline sample counts were 24, 23, 32, and 23 in the stated cohort order. GSE16879 used endoscopic/histologic response and GSE73661 used mucosal healing; other series retained their deposited response labels. The gp130-axis score averaged within-cohort gene z-scores for OSMR, IL6ST, LIFR, IL6R, IL11RA, IL6, IL11, OSM, LIF, and STAT1. Comparators were OSMR alone and an Arijs gene-set score comprising IL13RA2, TNFRSF11B, STC1, PTGS2, and IL11~\cite{arijs2009infliximab}. Both multigene scores averaged within-cohort gene z-scores. Gene sets and the direction ``higher score predicts nonresponse'' were fixed before evaluation. Independent rank-based AUC calculations matched the native results.

Supplementary investigator-led uncertainty checks used 10,000 patient-ID cluster-bootstrap draws per cohort, with seeds 20261130--20261133 in the stated order. All observations belonging to a selected ID were retained with multiplicity; identical draws were used across scores and paired differences. One-class draws were omitted, leaving 9,999, 10,000, 9,994, and 9,999 valid replicates. GSE23597 contained 32 observations and 31 distinct patient-ID labels; the other cohorts had one observation per retained ID. The percentile intervals condition on the fixed scores. These additional calculations were recorded separately from the original agent execution and evidence contract.

\begin{table}[!htb]
  \centering
  \small
  \caption{Baseline anti-TNF nonresponse AUCs and 95\% patient-ID cluster-bootstrap intervals.}
  \label{tab:osmr-auc-ci}
  \begin{tabular}{lccc}
    \toprule
    \apxhead \textbf{Cohort} & \textbf{OSMR} & \textbf{gp130-axis} & \textbf{Arijs} \\
    \midrule
    GSE16879 & 0.773 [0.523, 0.968] & 0.914 [0.773, 1.000] & 0.914 [0.769, 1.000] \\
    GSE12251 & 0.788 [0.569, 0.962] & 0.909 [0.762, 1.000] & 0.962 [0.873, 1.000] \\
    GSE23597 & 0.651 [0.440, 0.846] & 0.834 [0.593, 1.000] & 0.846 [0.652, 0.985] \\
    GSE73661 & 0.742 [0.492, 0.947] & 0.850 [0.666, 0.978] & 0.858 [0.682, 0.985] \\
    \bottomrule
  \end{tabular}
\end{table}

Paired gp130-minus-OSMR AUC differences were 0.141 [95\% CI $-0.008$, 0.336], 0.121 [$-0.032$, 0.318], 0.183 [$-0.082$, 0.438], and 0.108 [$-0.050$, 0.302]. Corresponding gp130-minus-Arijs differences were 0.000 [$-0.109$, 0.097], $-0.053$ [$-0.190$, 0.053], $-0.011$ [$-0.119$, 0.089], and $-0.008$ [$-0.135$, 0.119]. All intervals included zero, leaving the paired discrimination comparisons inconclusive.

Native commands, script/input hashes, return codes, checkpoints, and output checksums were retained alongside normalized claims. Following a investigator-performed serialization repair, evidence verification passed 32 required fields against 150 artifacts. The repair converted 24 non-finite auxiliary metadata placeholders to JSON \texttt{null} and updated one normalized-artifact hash; scientific estimates, claim values, and other artifact hashes were preserved. Original files and historical workflow status remain in the audit records.

The analysis covered trial interpretation, UC cell-state analysis, receptor decomposition, and four anti-TNF expression datasets. The cohorts were not established to be patient-disjoint, particularly where they derive from ACT~1. Mechanistic and biomarker inferences are retrospective, with treatment benefit and the causal explanation for vixarelimab failure remaining questions for subsequent studies. Plotting inputs and an independent verification entry point are retained with the source package; large matrices and the runtime environment are stored separately.

\par\endgroup

\subsubsection{Application 3 Supplementary Details}
\label{sec:appendix-viro}
\begingroup
\emergencystretch=3em

The workflow evaluated ViroBench \texttt{ALL-taxon-genus}~\cite{ye2026virobench} ($58{,}314$ viral genomes totaling 1.277~Gb: 46,651 training, 5,831 validation, and 5,832 holdout sequences). Although no \texttt{taxid} is shared across splits, 97.9\% of holdout genomes belong to genera present in training, and training labels span 541 legal five-rank lineages (28 kingdoms, 51 phyla, 187 classes, 342 orders, and 305 families). Holdout ground-truth labels were kept outside the sandbox, and external sequence databases, alignment servers, and pretrained checkpoints were prohibited under CPU-only execution (8 threads).

Querying the ecosystem returned 50 candidate components, from which the co-evolving harness composer selected the in-house Skill \texttt{viral-genome-taxonomy-cpu}. Because public catalog entries lacked an offline sequence-only taxonomy workflow, this general-purpose, answer-free CPU procedure was synthesized on demand and admitted through the ecosystem's three-stage auditing pipeline (\Cref{sec:eco-qc,sec:composer-evolution}: installation, isolated host-behavior, and deterministic integration checks). Incompatible or boundary-violating candidates were excluded, including external database and sequence-lookup interfaces (\texttt{bio-ena-database}, \texttt{ensembl\_get\_taxonomy}, \texttt{ucsc\_get\_sequence}), reference-dependent alignment or metagenomics protocols (\texttt{microbiome-taxonomy-assignment}, \texttt{bio-longread-alignment}), and generic organism-classification Skills. In revision~2 of the specification, the composer bounded parallel tool calls to 2 and attached a 10-check contract enforcing train-only fitting, exact schema and metric agreement ($<10^{-6}$), non-empty figures, and end-to-end replay; the medical agent loaded the Skill at step~1 and finished in 34.4~min (39 calls, 2.39~M tokens, zero tool errors).

Following the Skill, the pipeline extracted 3,281 sequence-only features per genome without using CSV metadata: 2,760 reverse-complement canonical 3- to 6-mer frequencies, 485 six-frame codon, amino-acid, and dipeptide compositions, 16 dinucleotide odds ratios, 9 base-composition and CpG statistics, 6 genome-architecture summaries, and 5 open-reading-frame coding features. It trained a shared-trunk multi-head residual MLP in PyTorch CPU (512 hidden units, LayerNorm, SiLU, dropout 0.2, 28 epochs, AdamW with cosine decay, damped inverse-frequency class weights capped at 20, label smoothing 0.05) strictly on the training split across three random seeds (\texttt{train\_only} regime), reserving validation solely for decoding selection.

Both ViroBench protocols score each rank separately. The official protocol removes the genomes whose label at that rank does not occur in the training split and computes Macro-F1 over every label that occurs in the ground truth or the predictions of the remaining genomes, so a label that is predicted but never true contributes an F1 of zero. The all-sample protocol applies the same averaging without removing any genome. Avg-5 is the arithmetic mean of the five per-rank values. On the holdout, the all-sample Avg-5 Macro-F1 was 74.35\%, lower than under the official protocol because a closed-set classifier cannot predict labels absent from training. Lineage consistency, the share of predicted five-rank tuples that match a lineage in the training or validation labels, was 100\% on validation and holdout.

For joint decoding, the per-rank softmax probabilities were averaged over three seeds, divided by the training label frequency raised to $\tau$, and renormalized. Each of the 541 training lineages was scored as $\sum_r w_r \log(\tilde{p}_r + 10^{-8})$, where $\tilde{p}_r$ is the adjusted probability of the lineage's label at rank $r$, and the highest-scoring lineage was assigned. The exponent $\tau$ and the rank weights were chosen on validation alone by maximizing the official Avg-5 Macro-F1 over $\tau \in \{0, 0.1, 0.2, 0.3, 0.45\}$ and a fixed set of weight vectors, which selected $\tau = 0.3$ and $w = (0.25, 0.5, 0.5, 1.0, 2.0)$ from kingdom to family. On validation, legal-lineage decoding raised official Avg-5 Macro-F1 from 68.3\% (independent per-rank argmax, 6.2\% unseen combinations or 93.8\% consistency) to 83.3\% (100\% consistency).

\begin{table}[!htb]
  \centering
  \small
  \caption{Holdout five-rank Macro-F1 (\%) on ViroBench \texttt{ALL-taxon-genus} ($n = 5{,}832$). Official-protocol baselines are from Ye et al.~\cite{ye2026virobench}.}
  \label{tab:viro-per-rank}
  \begin{tabular}{lccc>{\columncolor{ApxOurs}}c>{\columncolor{ApxOurs}}c}
    \toprule
    \apxhead \textbf{Rank} & \textbf{Valid ($n$)} & \textbf{BiLSTM} & \textbf{74-NFM Best} & \textbf{\SystemName (Seen)} & \textbf{\SystemName (All)} \\
    \midrule
    Kingdom & 5,831 & 68.34 & 80.84 & 94.21 & 86.36 \\
    Phylum  & 5,830 & 68.92 & 77.56 & 90.86 & 83.40 \\
    Class   & 5,821 & 69.02 & 78.07 & 85.65 & 67.81 \\
    Order   & 5,812 & 62.25 & 69.10 & 80.00 & 58.64 \\
    Family  & 5,827 & 61.70 & 74.56 & 78.29 & 75.55 \\
    \apxmidrule
    \apxgroup Avg-5   & ---   & 66.05 & 76.03 & \textbf{85.80} & 74.35 \\
    \bottomrule
  \end{tabular}
\end{table}

In the long-tail analysis (\Cref{fig:case3}c, right), per-family F1 was computed on the 5,827 holdout genomes whose family occurs in training, for each of the 226 families present among them. A group's Macro-F1 is the unweighted mean of its families' F1, and its 95\% CI is the 2.5th--97.5th percentile range over 2,000 bootstrap resamples of those families. The mean over all 226 families (79.7\%) exceeds the official family Macro-F1 (78.3\%) because the official averaging also counts families that occur only in predictions.

Independent verification passed all 7/7 deliverables, exact validation agreement ($<10^{-6}$), 99.36\% official-seen accuracy (14 kingdom errors), and a 371.4~s (6.2~min) cold-start rerun (3.43~GB peak RSS); predictions, audit logs, and the version-pinned specification are retained for reuse. Main limitations are closed-set decoding on unseen holdout taxa and scarce-family recall (59.7\% Macro-F1 for 1--5 training genomes vs.\ 93.5\%--99.3\% for $\ge 16$).

\par\endgroup

% \subsubsection{Application 4 Supplementary Details}
% \tbd{Jianghan: Data provenance, mounted plugin entries, verification checks, and extended outputs for \Cref{sec:case4}.}

\subsubsection{Application 5 Supplementary Details}
\label{sec:appendix-pdl1}
\begingroup
\emergencystretch=3em

The task reproduced the automated PD-L1 brightfield IHC whole-slide image (WSI) Tumor Proportion Score (TPS) algorithm of Yan et al.~\cite{yan2024pdl1} on a frozen multi-tissue cohort of 12~pyramidal TIFF WSIs (2.09~GiB) paired with slide-level pathologist TPS annotations and clinical metadata. The 12~slides spanned lung carcinoma (slides \texttt{001}, \texttt{002}, \texttt{004}), breast carcinoma (\texttt{003}), melanoma (\texttt{007}, \texttt{008}, \texttt{010}, \texttt{011}, \texttt{012}), basal cell carcinoma (\texttt{009}), and two unannotated primary sites (\texttt{005}, \texttt{006}), stained with three clinical PD-L1 antibody clones: 22C3 (6 slides), ZR3 (4 slides), and SP263 (2 slides). As in Yan et al., all 12~slides were processed with the same global parameters. No manual cell-center annotations, pixel-level tumor masks, or task-specific training weights were provided, and TIFF resolution tags lacked valid physical pixel spacing (\texttt{mpp}), requiring an explicit assumed $40\times$ base magnification ($0.5~\mu\mathrm{m}/\mathrm{px}$ at downsample $2.0\times$).

Across two focused ecosystem queries returning 16~hits (13~unique candidates), hardware-compatibility probing detected the mounted single-GPU NVIDIA~A100-SXM4-80GB inference service (79.25~GiB VRAM) and prioritized the in-house brightfield IHC pathology Skill \texttt{quantitative-ihc-wsi-gpu} ahead of CPU and missing-dependency entries. Because existing public catalog entries lacked a runnable GPU brightfield IHC scoring procedure, this general-purpose, answer-free Skill was synthesized on demand and admitted through the ecosystem's three-stage auditing pipeline (\Cref{sec:eco-qc,sec:composer-evolution}: installation, isolated host-behavior, and deterministic integration checks). Its CPU-runnable counterpart (\texttt{quantitative-ihc-wsi-cpu}) was attached only as a fallback and was not used, while off-task entries (generic Hugging Face object detection \texttt{hfinference\_detect\_objects}, a persona-only pathologist prompt, dMMR colorectal histopathology, amyloid-$\beta$ plaque quantification, and non-pathology genomics and metabolomics Skills) were excluded.

In revision~2, the composer bounded parallel tool calls to 2 and attached an 8-check contract covering replay, CSV schemas, single global threshold enforcement, arithmetic and monotonic TPS checks, non-blank validation across all 51~PNGs, and refusal to fabricate cell-detection MAE or MACE. Assembly took 64~s and end-to-end execution took 43.0~min (41.0~min medical agent, 58~s verification; 82 calls, 3.70~M tokens, 93.3\% cache hit, zero tool errors).

Using the single-GPU NVIDIA~A100 inference service exposing pretrained ResNet50-Kather100k~\cite{kather2019predicting}, InstanSeg brightfield nuclear segmentation~\cite{goldsborough2024instanseg}, and HoVer-Net PanNuke five-class nuclear typing~\cite{graham2019hovernet,gamper2020pannuke}, the 1,245-line pipeline estimated per-slide blank-glass white points (98th percentile of bright neutral pixels) and applied total optical-density tissue masking ($\mathrm{OD} > 0.03$) on coarse thumbnails (max dimension 1,400~px); aligning tile-coverage gating to total optical density retained faintly stained basal cell carcinoma tissue (\texttt{009}). Peripheral right-margin connected components smaller than 80\% of the primary tissue area (centroid $x > 0.70$) were excluded as on-slide control islands, removing 21~control islands across 7~slides while preserving a minimum-25\%-area safety fallback. Deterministic grid sampling (level-0 stride 1,536~px, tissue coverage $\ge 55\%$) proposed 516~candidate tiles ($224\times 224$~px at $0.5~\mu\mathrm{m}/\mathrm{px}$), which ResNet50-Kather100k ranked using tumor probability, normalized hematoxylin cellularity, and adipose/background/debris penalties without using DAB intensity, selecting up to 24 patches per slide (282~total $512\times 512$-px patches; 18 on low-tissue slide \texttt{005}).

Fused InstanSeg and HoVer-Net inference detected 48,954~nuclei, trimmed the largest 6\% nuclear areas per slide following Yan et al., and retained 27,377~viable tumor cells (slide \texttt{005} contained 178 detected cells and 116 post-trim tumor cells, triggering the prespecified $<150$-cell non-dead/non-connective fallback). Ruifrok--Johnston H-DAB optical-density deconvolution~\cite{ruifrok2001quantification} classified each pixel as DAB-positive ($\mathrm{OD}_{\mathrm{DAB}} \ge 0.14$, $\mathrm{OD}_{\mathrm{DAB}} > 0.75\,\mathrm{OD}_{\mathrm{H}}$, warm-brown guard $R - B \ge 14$, dark-pigment guard $R \ge 52$ and gray $\ge 45$). For each tumor cell $i$, $R_i$ is the fraction of DAB-positive pixels in a 16-px-radius ($804\text{-px}^2$) disk centered on the cell; the cell is PD-L1-positive when $R_i > T$, and slide TPS is the percentage of positive cells among retained tumor cells. The task specified this circular region and $R_i > T$ rule and required at least $T \in \{0.001, 0.005, 0.1, 0.5\}$, whereas Yan et al.\ measured the brown-area fraction within dilated nuclear contours. The pipeline swept 14~global thresholds ($T \in \{0.001, 0.005, 0.01, 0.02, 0.05, 0.1, 0.15, 0.2, 0.3, 0.4, 0.5, 0.6, 0.7, 0.8\}$).

Mixed pathologist scores were mapped under a prespecified rule ($<1\% \to 0.5\%$ on $[0, 1)$, $1\text{--}5\% \to 3.0\%$ on $[1, 5]$, $\ge 1\%\text{--}<10\% \to 5.5\%$ on $[1, 10)$, exact labels unchanged). Maximizing $\mathrm{ICC}(3,1)$ on midpoints (equivalent to maximizing $\mathrm{ICC}(3,k)$ for two raters) selected $T^* = 0.05$ ($F = 14.31$, $\mathrm{df}=11,11$, $P = 5.67 \times 10^{-5}$). \Cref{tab:pdl1-concordance} summarizes concordance; at $T^* = 0.05$ (all 12), $\mathrm{ICC}(2,1) = 0.876$ (95\% CI 0.63--0.96), interval containment was 55.6\% (5/9), and $<5/5\text{--}50/\ge 50\%$ stage agreement was 58.3\% (7/12), while at $T = 0.10$, $\mathrm{ICC}(2,1) = 0.869$, clinical three-tier agreement reached 83.3\% (10 of 12 slides), and interval containment reached 66.7\% (6/9). The pipeline sweep gave $\mathrm{ICC}(3,k) = 0.916$ at $T = 0.15$; independent evaluation rescored $T^*$ and the four task-required thresholds.

\begin{table}[!htb]
  \centering
  \small
  \caption{Slide-level PD-L1 TPS concordance on the multi-tissue IHC cohort (single-GPU NVIDIA~A100 pipeline). MAE and RMSE are in percentage points (pp).}
  \label{tab:pdl1-concordance}
  \begin{tabular}{lcccccc}
    \toprule
    \apxhead \textbf{Operating Point} & \textbf{$\mathrm{ICC}(3,k)$ [95\% CI]} & \textbf{$\mathrm{ICC}(3,1)$} & \textbf{$r$ / $\rho$} & \textbf{MAE (Mid / Int)} & \textbf{RMSE} & \textbf{3-Tier} \\
    \midrule
    $T^* = 0.05$ (all 12)    & \textbf{0.930} [0.76, 0.98] & 0.869 & 0.907 / 0.248 & 8.40 / 7.59 & 12.08 & 75.0\% \\
    $T^* = 0.05$ (unique 10) & 0.931 [0.72, 0.98]          & 0.870 & 0.907 / 0.265 & 9.13 / 8.57 & 13.01 & 70.0\% \\
    $T = 0.10$ (all 12)      & 0.925 [0.74, 0.98]          & 0.860 & 0.939 / 0.270 & 7.05 / 6.53 & 11.88 & 83.3\% \\
    \bottomrule
  \end{tabular}
\end{table}

Across all 168~rows and 9/9~deliverables, TPS arithmetic error was $<4.8 \times 10^{-5}$~pp, all 12/12 slides were strictly non-increasing in $T$, duplicate pairs (\texttt{007}/\texttt{011}, \texttt{008}/\texttt{012}) showed 0.00~pp difference, and an independent 288.6~s (4.8~min) cold-start replay matched all predictions (0.00~pp max deviation). Without cell-center labels, detection was audited via morphology and stain consistency (27.4\% mean hematoxylin coverage, 3.78--6.31~$\mu\mathrm{m}$ median nuclear diameter, local overlays). Post-run feedback closed as pass, archiving the verified specification with follow-up diagnostics (adding top-level \texttt{cell\_positivity\_summary.json} and OD-space melanin--DAB separation).

Remaining limitations include light-brown melanin overlap with DAB in melanoma slides (\texttt{010}: predicted 21.52\% vs.\ 2\%; \texttt{007}, \texttt{011}: 10.39\% vs.\ 1--5\%), faint membrane staining below the 0.14~DAB OD cutoff in basal cell carcinoma (\texttt{009}: predicted 0.00\% vs.\ 15\%), sparse cellularity in slide \texttt{005}, assumed magnification without valid \texttt{mpp}, and wide confidence intervals reflecting the small 12-slide validation cohort.

\par\endgroup

\end{document}